\documentclass[10pt, journal, a4paper, final, twoside]{IEEEtran}
\usepackage{nicematrix, cite,graphicx,subfigure,mhchem,amsmath, mathtools}
\usepackage{amssymb}
\usepackage[T1]{fontenc}
\usepackage{color, colortbl}
\usepackage[english]{babel}
\usepackage[top=1.5cm,bottom=1.5cm,left=1.5cm,right=1.5cm,marginparwidth=1.75cm]{geometry}
\usepackage[colorlinks=true, allcolors=blue]{hyperref}
\usepackage{times}

\title{Decoding the Living Organism: A Deep Learning Digital Twin for Plant Stress Forecasting} 
\author{Serge Kernbach$^1$, Andreas Kernbach$^2$, Alper Yaman$^2$
\vspace{-4mm}
\thanks{$^1$ CYBRES GmbH, Research Center of Advanced Robotics and Environmental Science, Melunerstr. 40, 70569 Stuttgart, Germany, contact author: serge.kernbach@cybertronica.de.com}
\thanks{$^2$ Fraunhofer Institute for Manufacturing Engineering and Automation IPA, Nobelstr. 12, 70569 Stuttgart, Germany}
}
\date{}

\begin{document}
\maketitle

\begin{abstract}

This paper presents an AI-driven framework for multi-stress detection and forecasting in plants. Plant physiology is modeled using a hydrodynamic compartment approach parameterized by 12 phyto- and environmental sensors with 49 data channels. Stress estimation integrates 43 volumetric, dynamic, vegetation and environmental parameters, with all raw and processed data collected in the evolvable digital twin. Rather than serving as a static data repository, the digital twin embeds a deep learning core that models, predicts, and adapts to the living biological organism through non-invasive multi-sensory observation. This core comprises three interconnected modules: autoencoders that extract lower-dimensional latent representations to construct principal components characterizing plant health; physiological stress indexes (PSI) computed directly from this latent space; and an integrated Transformer that captures complex nonlinear dynamics to forecast PSI with a horizon of up to 7 days. A closed-loop LLM co-pilot dynamically synthesizes target-specific diagnostic latent spaces for autonomous anomaly explanation. Evaluating PSI over both current and predicted states reveals state divergences, enabling early assessment of future physiological risks and triggering protective, closed-loop plant-care actions. Experimental validation was conducted across five indoor setups using \textit{Dracaena fragrans} and a network of outdoor phytoecological monitoring stations. The dataset spans six months (October to March), exceeding $10^7$ samples and covering seven distinct chemical, light, thermal, and hydrologic stressors. Among the evaluated PSI metrics, inter-organ phase coherence provides the most robust indicator of plant health. Operating in real-time on low-power edge hardware, the proposed biosensing platform supports on-site adaptation across diverse plant species, offering decision support through intuitive traffic-light logic and actionable agronomic reasoning.
\begin{figure}[h]
\centering
\subfigure{\includegraphics[width=.47\textwidth]{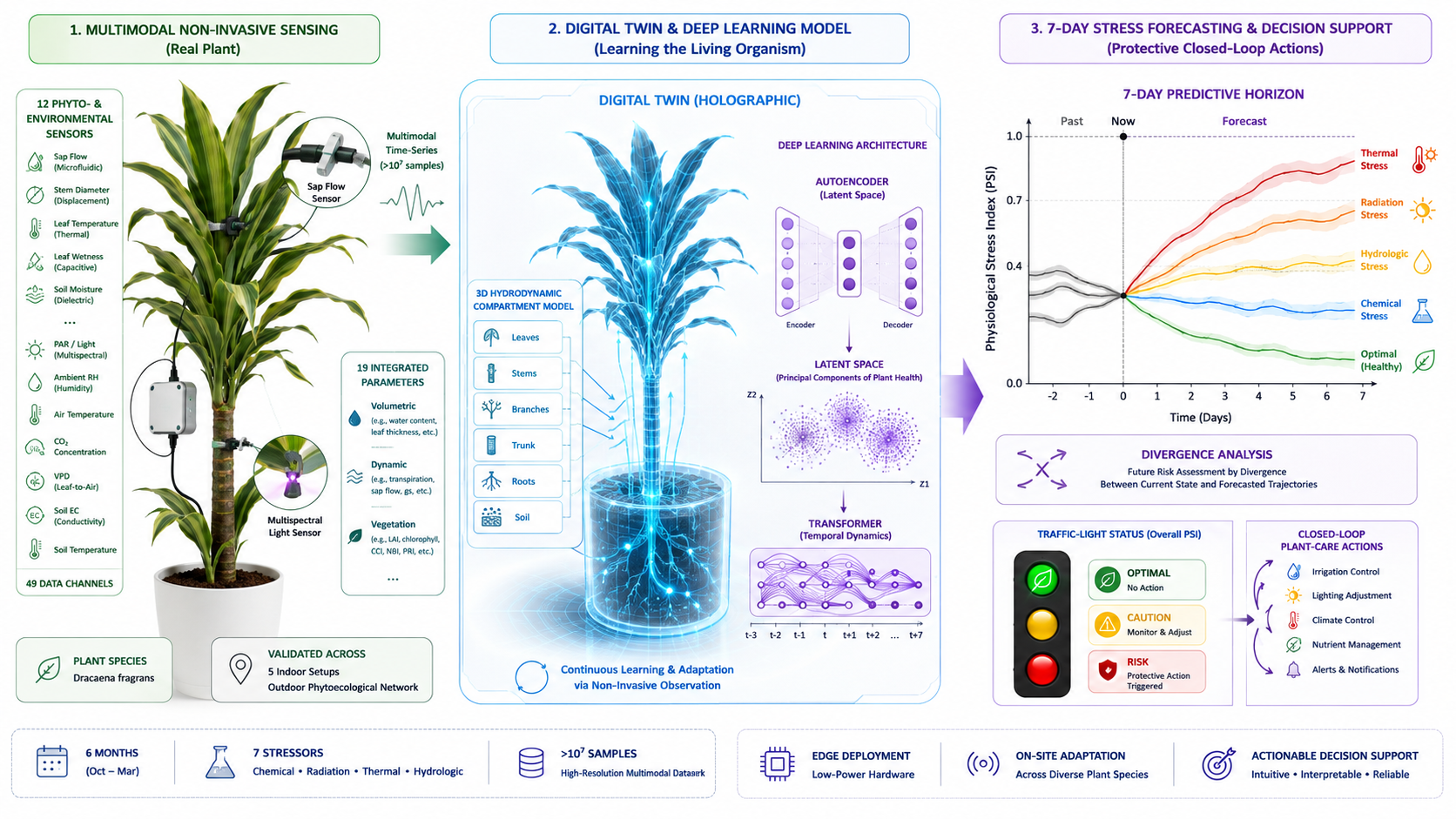}}
\end{figure}

\end{abstract}


\section{Introduction}

In-situ bio- and phytomonitoring \cite{kernbach2026Ozone} enables rapid assessment of physiological states across biological, agricultural, and biomedical domains \cite{Kernbach18Yeasten}. In plant science, phytosensing supports stress detection, crop productivity enhancement, water and energy optimization, and reduction of agrochemicals \cite{kernbach2024Biohybrid}. Modern systems increasingly integrate AI tools for classification, recognition, and forecasting \cite{Buss23, WEN2025696}.

Within these systems \cite{10.1038/s41598-025-26184-w}, plant stress is typically quantified as a deviation from non-stressed dynamics derived from past states. However, because plant physiology is influenced by unobservable internal processes and environmental fluctuations, obtaining clean non-stressed training data is rarely feasible. Combining data-driven and biological models resolves this by turning sensor data into physiologically grounded agronomic insights. Such integrative strategies are applied in bioinformatics \cite{Morehead25}, agriculture \cite{life12091430}, and cognitive sciences \cite{dehghani2024} through constraint-based formulations, context-aware reasoning, multi-omics \cite{ZhouShen2024}, and rule-based systems \cite{Fages2020}.

In this work, we propose a novel hybrid bio-AI framework based on the co-evolution of data-driven and biological models with living organisms -- conceptualized as an evolvable digital twin \cite{pylianidis2021digital, verdouw2021digital, OJO2026101935}. Rather than serving as a static data repository, the digital twin embeds a deep learning core that models, predicts, and adapts to the living system through non-invasive multi-sensory observation. This core extracts lower-dimensional latent representations to construct principal components of plant health \cite{11569199, sharma2025variationalautoencoders, Cum25}, conducting stress analysis directly within the latent space. We evaluate variational \cite{kingma2019introduction}, LSTM \cite{hochreiter1997long}, and Transformer-based \cite{vaswani2017attention} autoencoders to form a space where diurnal cycles are projected into a closed trajectory representing homeostasis. Trajectory divergence signals metabolic disruption and determines a Physiological Stress Index (PSI) mapped to a three-level scale (green, yellow, red). Comparing PSIs across past, current, and forecasted states provides early warning of physiological risks to guide decision-making. To enable multi-step forecasting, autoregressive LSTM and Transformer models predict future state trajectories within the latent space. 

Validation of the proposed approach was performed across five experimental indoor setups with \textit{Dracaena fragrans} and a network of outdoor phytoecological monitoring stations. Physiological parameters were acquired using 12 electrochemical, multispectral, dielectric and environmental sensors yielding 49 data channels with 7 sps sampling rate. The system was applied both to real-time measurements and to offline analysis of recorded datasets with about $10^7$ samples collected between October and March that included seven chemical, mechanical, light, temperature and water deficit stressors. The key results are related to identified reliable PSI for characterizing multi-stress, their optimal forecasting horizon and further bio-AI integration. The main goal of this work is to develop an AI-based biosensing system for real-time on-site monitoring in agriculture, offering simple traffic-light decision support that can be used by non-experts.

\section{Methods and setup}
\label{sec:MethodsSetup}

\begin{figure*}[htp]
\centering
\subfigure{\includegraphics[width=1.\textwidth]{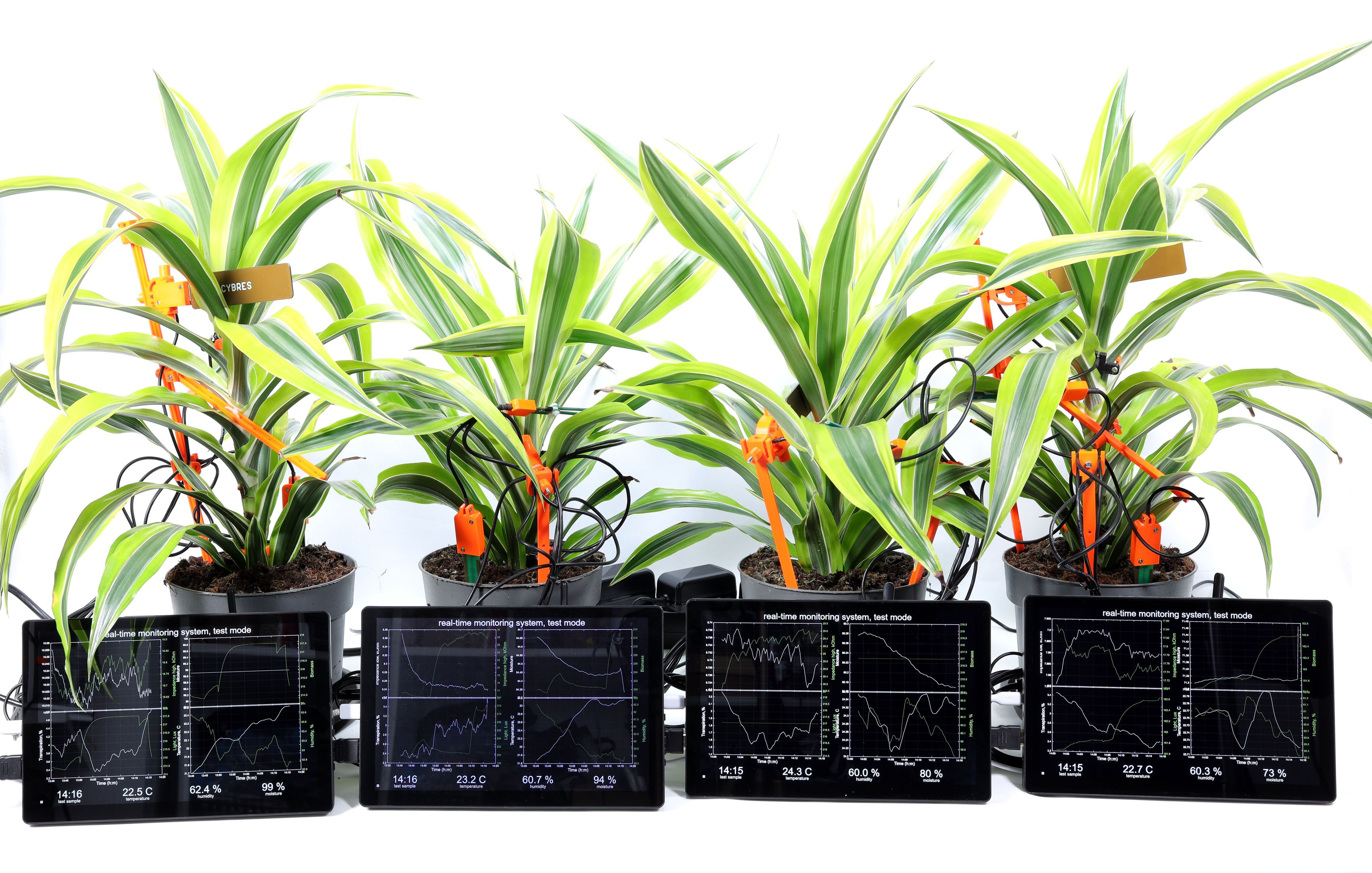}}
\caption{\small Four identical setups with \textit{Dracaena fragans} plants, phytosensors and low-power edge PC used in experiments. \label{fig:setup}}
\end{figure*}

\begin{figure}[htp]
\centering
\subfigure{\includegraphics[width=.49\textwidth]{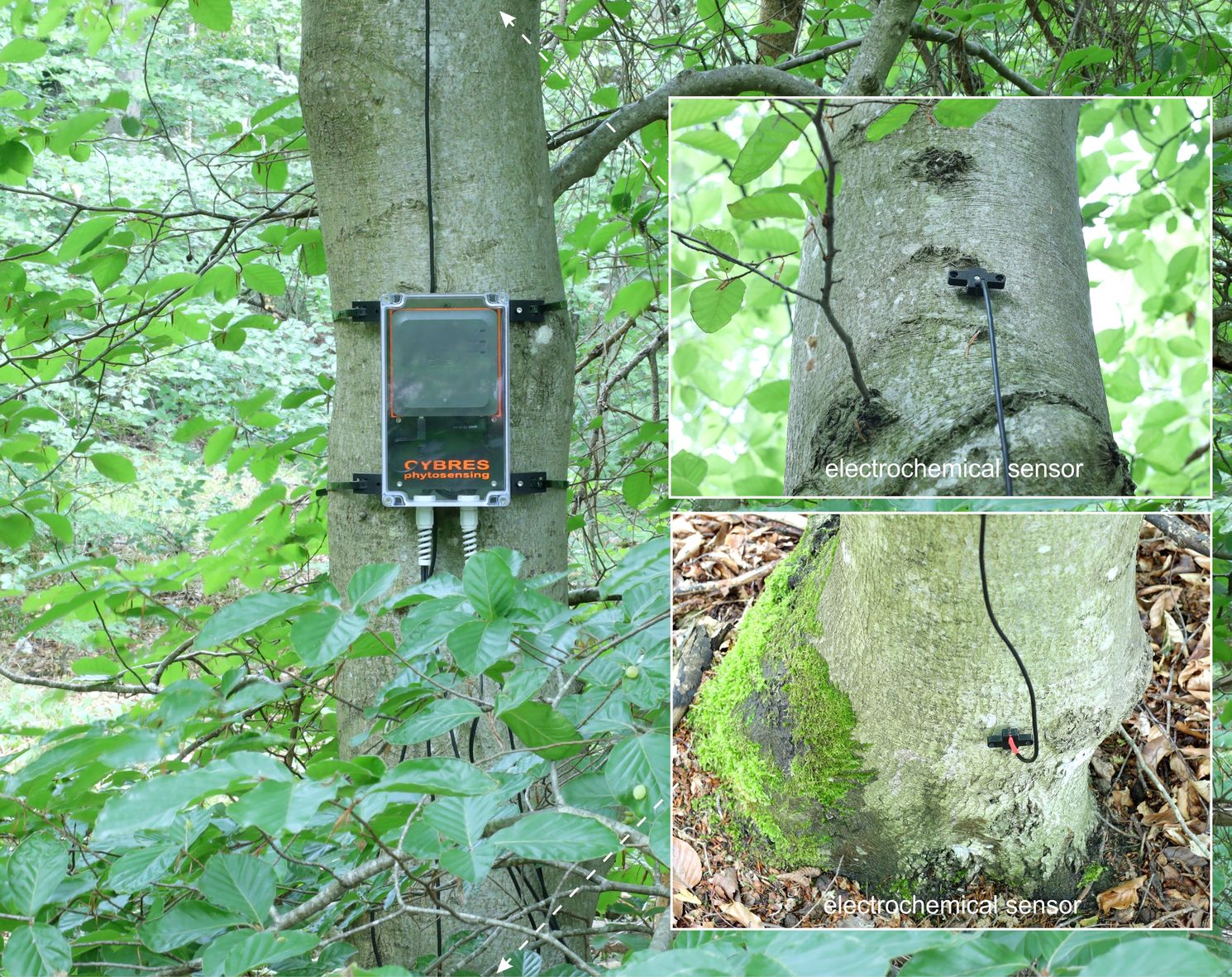}}
\caption{\small Outdoor setup for phytoecological monitoring. \label{fig:outdoor_setup}}
\end{figure}

\textbf{Setup.} The indoor experimental setup is shown in Fig. \ref{fig:setup}. It consists of four identical phytosensors with a low-power Edge PC and \textit{Dracaena fragrans} plants distributed in different environments. The setup 5 is additionally equipped with the optical sensor and isolated in a separate room. Phytosensors collect biological data with 7 sps rate. The outdoor setup \cite{CYBAPP29}, see Fig. \ref{fig:outdoor_setup}, uses the same system and electrodes in IP65 protection package and WiFi connectivity for data transfer to the main PC.   

\begin{figure}[htp]
\centering
\subfigure[\label{fig:opticalSensor}]{\includegraphics[width=.49\textwidth]{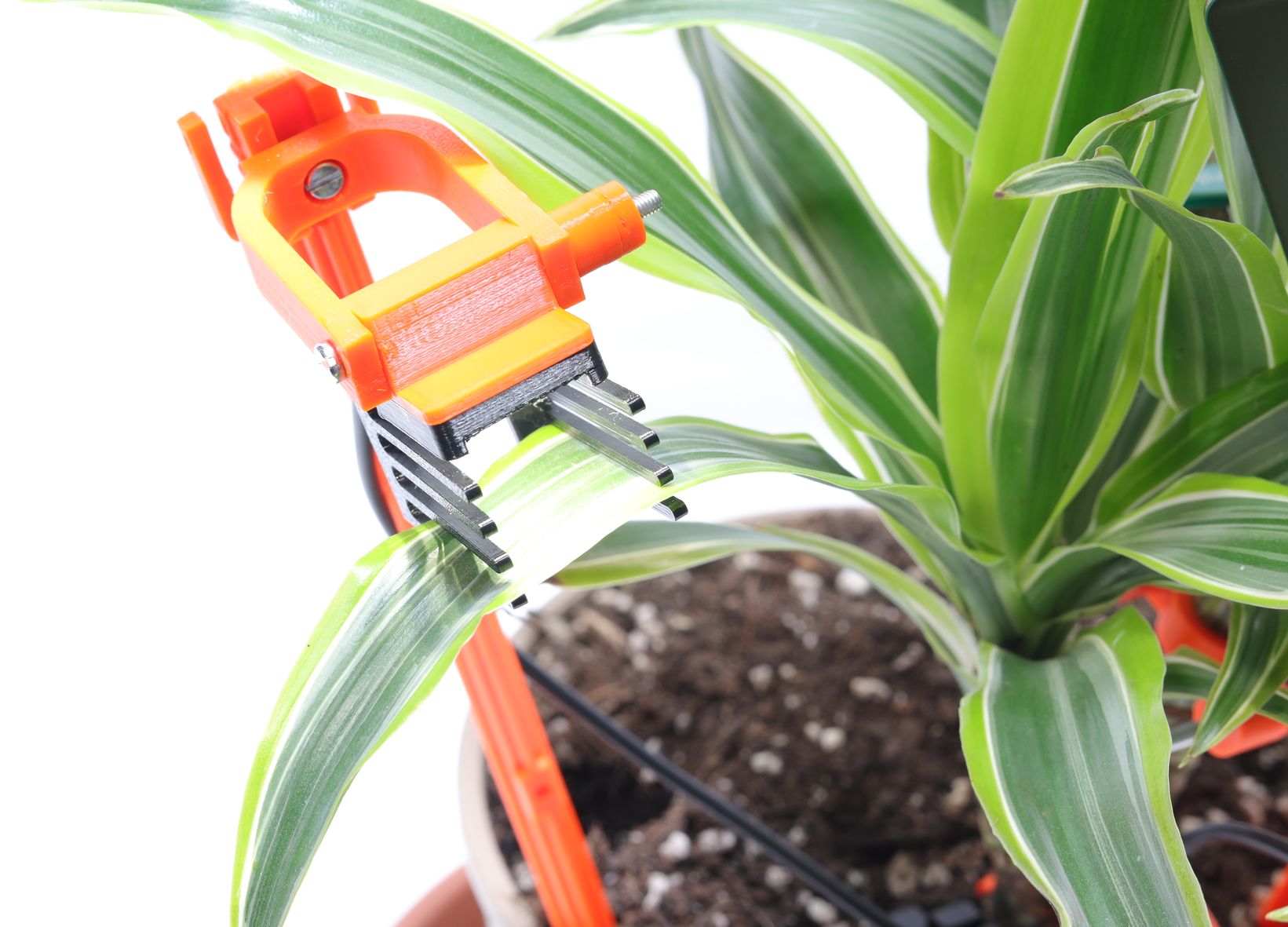}}
\subfigure[\label{fig:sensorsPlacement}]{\includegraphics[width=.49\textwidth]{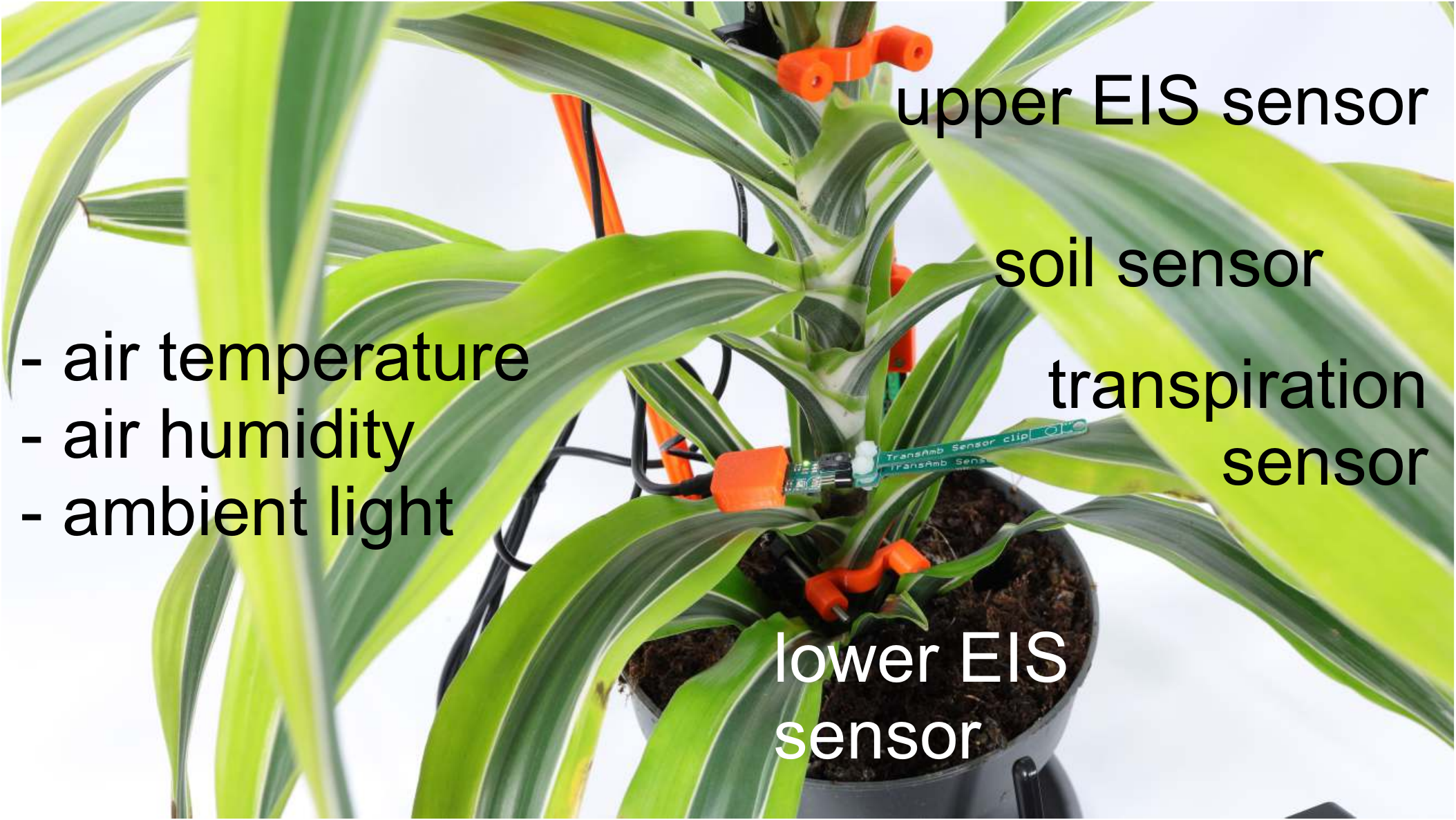}}
\caption{\small Placement of sensors: \textbf{(a)} Optical sensor for PAR, spectral reflectance and fluorescence measurements based on AS7343 14-channel multi-spectral VIS/NIR chip; \textbf{(b)} EIS, transpiration, soil and environmental sensors. The wet biomass sensor (long brawn plate) is located in the top area of the plant.}
\end{figure}

The phytosensing system follows the simplified compartment model \cite{10.1093/jxb/erq018, STEUDLE1997259} of fluids transportation between \mbox{root-,} stem- and leaf- areas of plants. Using the hydrodynamic model for estimation of physiological state is validated by previous publications \cite{kernbach2024Biohybrid,kernbach2026Ozone} demonstrated its stability and accuracy for stress detection. The dynamics of this process is captured by optical, electrochemical impedance (EIS), and dielectric sensors, see Table \ref{tab:sensors}, combined in compartments. The optical sensor \cite{quiroz:hal-02512338} is based on AS7343 multispectral chip for fluorometric and reflectance \cite{agronomy12051174} measurements. This sensor estimates the chlorophyll content by measuring vegetation indices such as Photochemical Reflectance Index (PRI), Normalized Difference Vegetation Index (NDVI) \cite{rouse1974monitoring,tucker1979red,gitelson1996use} and others. Since this sensor produces light flashes, only the setup 5 collected  reflectance, EIS and biomass data, see Fig. \ref{fig:opticalSensor}. EIS sensors measure the ionic fluid content \cite{kernbach2024Biohybrid} and are used to estimate volumetric and dynamic parameters of water transport in root-stem, stem and stem-leaf compartments. 

\begin{table}[h]
\begin{center}
\caption{\small Overview of available and used sensors. \label{tab:sensors}}
\fontsize {9} {10} \selectfont
\vspace{-5mm}
\begin{tabular}{
p{.7cm}@{\extracolsep{3mm}}
p{2.4cm}@{\extracolsep{3mm}}
p{3.0cm}@{\extracolsep{3mm}}
p{1.6cm}@{\extracolsep{3mm}}
}\hline \hline
area & sensor & measurement & parameter \\\hline
root & SMRP  & dielectric &  $V_{soil}$, $P_{root}$ \\ 
stem & lower EIS & electrochemical & $V_{lo}$ \\ 
stem & upper EIS & electrochemical & $V_{up}$ \\       
stem & EIS IvO & ionic, EIS & not used \\
leaf & transpiration & diff. humidity & $T$ \\ 
leaf & biomass & dielectric & $V_{leaf}$ \\
leaf & lidar   & optical, AS7343 & reflectance \\
leaf & lidar   & optical, AS7343 & chlorophyll \\
all  & bioelectric & action/systemic pot. & not used \\
VPD  & temp., hum. & calculation & $VPD$   \\
air  & pressure & on-chip & not used\\
light & ambient light & on-chip & $Li$ \\
fields & EMF, magnetic & on-chip & not used \\
\hline         
\end{tabular}
\end{center}
\end{table}

The biomass sensors in root and leaf compartments use dielectric measurements in the frequency range 0.5-3MHz and is based on different relative dielectric permittivity (dielectric constant) of materials. Considering a high air-water dielectric contrast, the sensor primarily measures a water content of organic tissues, its dynamics follows the wet biomass dynamics. Similar considerations are applied to the SMRP sensor -- beside the soil moisture, it is sensitive to the water storage capacity of the root zone and the parameters of water uptake by the roots.

\begin{figure}[htp]
\centering
\subfigure{\includegraphics[width=.49\textwidth]{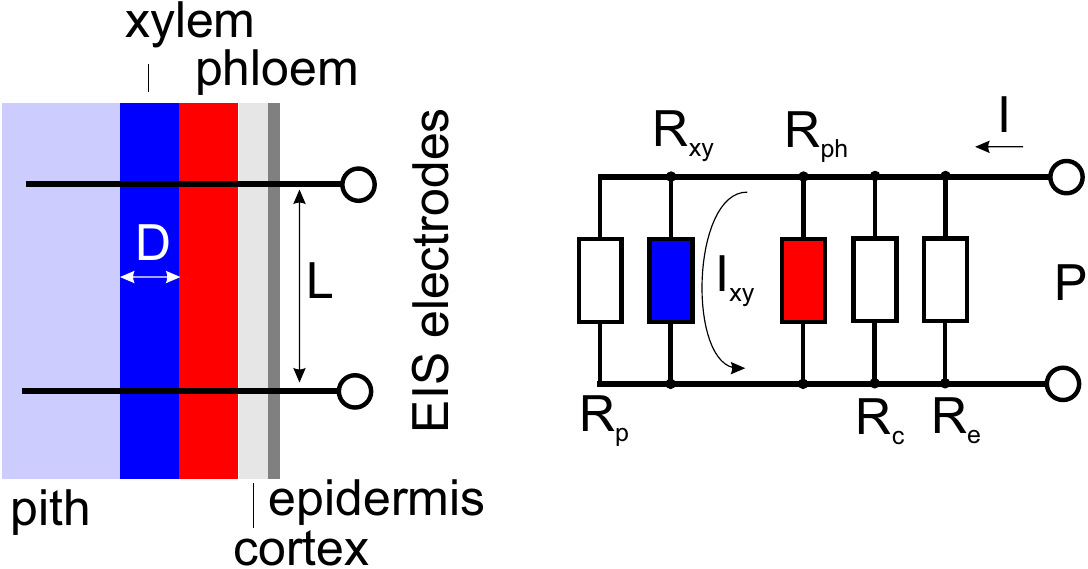}}
\caption{\small Model of plant tissues \cite{Ghoneim22} and equivalent electrical representation if the EIS needles penetrate all tissues, $L$ is a distance between electrodes, $D$ is the cross-section area of corresponding tissue, $P$ is applied electric potential, $I$ -- common current, $I_{xy}$ current through the xylem tissue. \label{fig:equivalent_scheme}}
\end{figure}

Bioelectric measurements are not included, as they do not contribute to the hydrodynamic model. EIS sensors operate in time-continuous mode, excluding spectral measurements for the ionic–organic IoV (differentiation between ionic and organic solutions) sensor \cite{kernbach2024Biohybrid}. Characterization of EIS sensors to light, temperature and irrigation is shown in \cite{kernbach2024Biohybrid}; optical and biomass sensors -- in \cite{CYBAPP28}. Placement of sensors on plants is shown in Fig. \ref{fig:sensorsPlacement}. EIS clip sensors have two stainless steel X5CrNi18-10 needles penetrating the stem for about 15mm. They are mounted on a small electronic board and fixed with two screws on the stem. If EIS needles penetrate all stem tissues, they can be considered in equivalent electrical representation as parallel connected resistors, see Fig. \ref{fig:equivalent_scheme}. 
For simplification, we focus only on the model of plant tissues \cite{Ghoneim22} as independent fluid channels with the cross-section area $D$, which is characterized by the conductivity $c$ of corresponding fluids. Since low-frequency current pathways follow extracellular fluids \cite{10.1002/vzj2.20082}, this assumption is valid also for non-vascular tissues (considerations on electrical conductivity 2.3 mS/cm -- 16.7 mS/cm of extracellular fluids can be guided by \cite{10.3389/fphys.2023.1132911}). Since electrochemical and hydrodynamic effects are defined by the current $I$ through each tissue, we can write 
\begin{eqnarray}
\label{eq:0a}
I=I_{e}+I_{c}+I_{ph}+I_{xy}+I_{p}=\nonumber\\=\frac{P}{L}(c_{e}D_{e}+c_{c}D_{c}+c_{ph}D_{ph}+c_{xy}D_{xy}+c_{xy}D_{xy}),
\end{eqnarray}
where $P$ is a potential applied to EIS electrodes and $L$ is a distance between them. Thus, the tissue current is proportional to the conductivity and cross-section area of corresponding tissue at low-frequency EIS. Considering a considerable conductivity difference between ionic and non-ionic fluids \cite{KASKONIENE2010801}, 
as well as the thickness difference between vascular tissues and e.g. epidermis \cite{Khateeb21}, we argue that the $I_{xy}$ component through xylem tissue has the largest contribution to the common EIS current $I$. Electrochemical measurements through the soil/water layers \cite{10.1002/vzj2.20082,Liu21} will introduce additional components in the expression (\ref{eq:0a}).    

The EIS measurement with $I_{xy}$ 
\begin{eqnarray}
\label{eq:0b}
\Delta I_{xy}=\frac{P}{L}(c_{xy}+\Delta c_{xy})(D_{xy}+\Delta D_{xy}),
\end{eqnarray}
has three components: $c_{xy}+\Delta c_{xy}$ (ionic dynamics), $D_{xy}$ (volumetric properties of xylem tissue), and $\Delta D_{xy}$ (dynamics of fluid flow). These measurements can be related to the compartments model from \cite{10.1093/jxb/erq018} that uses $F^{x}$, $F^{Pc}$ notation for denoting the fluid flow in xylem and phloem tissues. Instead of using the sap flow rate and resistance between compartments (based on the van den Honert model with Ohm’s law analogy), we use the volumetric $V=L D_{xy}$ and dynamic $\Delta V=L\Delta D_{xy}$ parameters, obtained from sensors (including ionic dynamics $\Delta c_{xy}$). Considering \ce{Na^+}, \ce{Cl^-}, \ce{Ca^{2+}}, \ce{NO_3^-} concentrations in xylem (only ionic components are electrochemically sensed) and that only $<$12\% of xylem import (9\% of uptake) is transported back to the root \cite{10.1093/jxb/erp352}, the most results in this work are linked to $F^{x}$ components, ionic fluids and upflow in xylem tissues.  

\textbf{Digital Twins (DT), Biological Modeling, and Machine Learning (ML).} A plant DT is defined as a dynamic, time-evolving representation of a living organism that continuously tracks its physiological state. Existing literature primarily addresses DT system architectures, IoT sensor integration, and data transmission protocols~\cite{pylianidis2021digital, verdouw2021digital, OJO2026101935}. While these frameworks provide essential infrastructure for greenhouse and field environments, they largely function as data management platforms that process real-time streams without embedding internal physiological models. In parallel, structural and biophysical modeling operates independently of DT frameworks, focusing either on spatial representations to measure morphology \cite{paulus2019microscopic, ZHANG2026} or on functional-structural plant models and physics-informed architectures that enforce domain-specific biological constraints~\cite{ranjan2026generative, karniadakis2021physics}. ML approaches for stress sensing classify biotic and abiotic stress from discrete data instances~\cite{s26041122, 10.3389/fpls.2023.1003150}, lacking temporal representations of physiological homeostasis. Advanced latent space representations (e.g., autoencoders) compress multi-sensor time series but evaluate physiological stress reactively only at current time~$t$ via reconstruction errors or latent deviations~\cite{11569199, sharma2025variationalautoencoders, Cum25}.

\begin{figure}[htp]
\centering
\subfigure{\includegraphics[width=.35\textwidth]{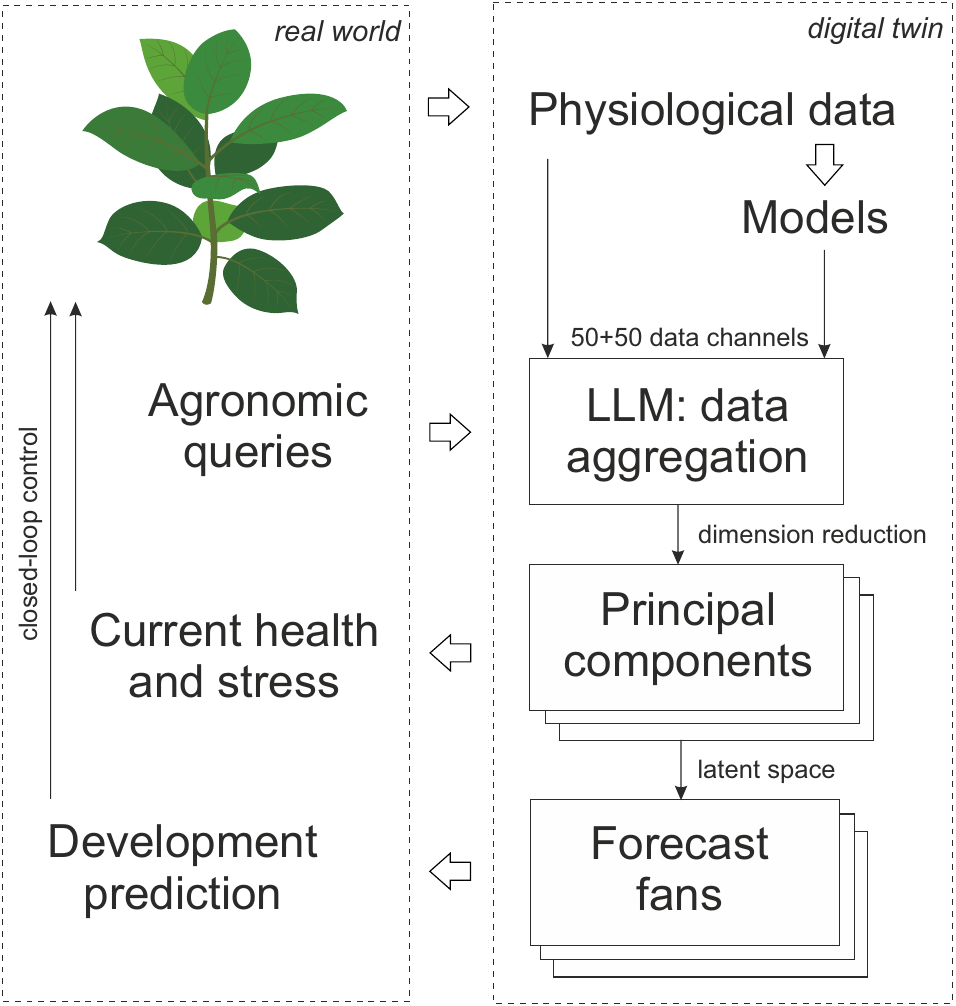}}
\caption{\small Digital twin as coupled biological-AI system that continuously tracks physiological state of plants and co-evolves together with living organisms. The LLM acts as an expert (by following \cite{Kernbach_LLM26}): given a specific agronomic query or biological problem, it dynamically aggregates relevant sensor streams and biological models. \label{fig:digitalTwin}}
\end{figure}

Consequently, a gap exists between structural DT architectures and reactive ML methods: current DTs remain constrained to data management, whereas latent space models evaluate stress exclusively at time~$t$. To bridge this gap, we formulate an evolvable DT engine that models physiological evolution directly within a latent space~$Z$. Instead of single-step reconstruction at time~$t$, our framework generates an autoregressive tensor of multi-step trajectory predictions across a time horizon~$H$, termed forecast fans ($\mathbf{F} \in \mathbb{R}^{N \times H \times D}$). Trajectory deviations within these forecasted phases are mapped to a Physiological Stress Index ($\text{PSI}$), transforming latent time-series modeling into an predictive DT component. To collect physiological parameters included in the feature space (Fig.~\ref{fig:digitalTwin}), we employ the closed-loop LLM Co-Pilot framework; its implementation details are published in~\cite{Kernbach_LLM26} and fall outside the scope of this study. The LLM acts as an expert context filter that dynamically directs attention toward relevant sensor streams based on specific agronomic queries. The selected channel configuration is then reduced to its principal latent components to construct the forecast fans.

\section{Stress detection} 
\label{sec:stressDetection}

Plant stress detection relies on identifying system-level deviations from physiological homeostasis~\cite{zhang2023plants}, grounded in three core principles: (1)~disruption of dynamic metabolic homeostasis~\cite{ghatak2018metabolomics}, (2)~phase shifts or amplitude dampening in diurnal circadian rhythms~\cite{xu2022circadian}, and (3)~failure of environmental compensation mechanisms, such as stomatal closure leading to energy-balance mismatches~\cite{roitberg2024compensatory}. The manifestation of these principles is strictly constrained by stress etiology, structural compartmentalization, and temporal response scales. Etiologically, abiotic stressors (e.g., drought, thermal shock) induce spatially uniform shifts in water potential and gas exchange, whereas biotic stressors (e.g., pathogen infection, herbivory) trigger systemic resistance cascades. Furthermore, physiological signals exhibit compartment-specific signatures: root zones manifest osmotic and ion-transport alterations, stem hydraulics exhibit sap-flow variations and acoustic emissions, and foliar canopies display thermal, fluorescence, and stomatal conductance shifts. Temporally, stress responses bifurcate into rapid dynamics (seconds to minutes) -- such as membrane depolarization, electrical action potentials, and reactive oxygen species bursts -- and slow dynamics (hours to days), involving transcriptomic reprogramming, pigment degradation, and morphological changes.

While stress originates at the molecular and cellular levels, it manifests through observable physiological phenomena; measuring these macro-level physiological expressions provides accessible, real-time proxies for underlying stress states. From a systems-theoretic and measurement perspective, plant stress can be defined defined as a breakdown in physiological predictability -- a state where the organism’s phase-space trajectory diverges from its expected baseline under given environmental conditions. We explore this approach in terms of inter-organ phase coherence in Sec. \ref{sec:integrationBioAI}.

\begin{figure}[htp]
\centering
\subfigure{\includegraphics[width=.49\textwidth]{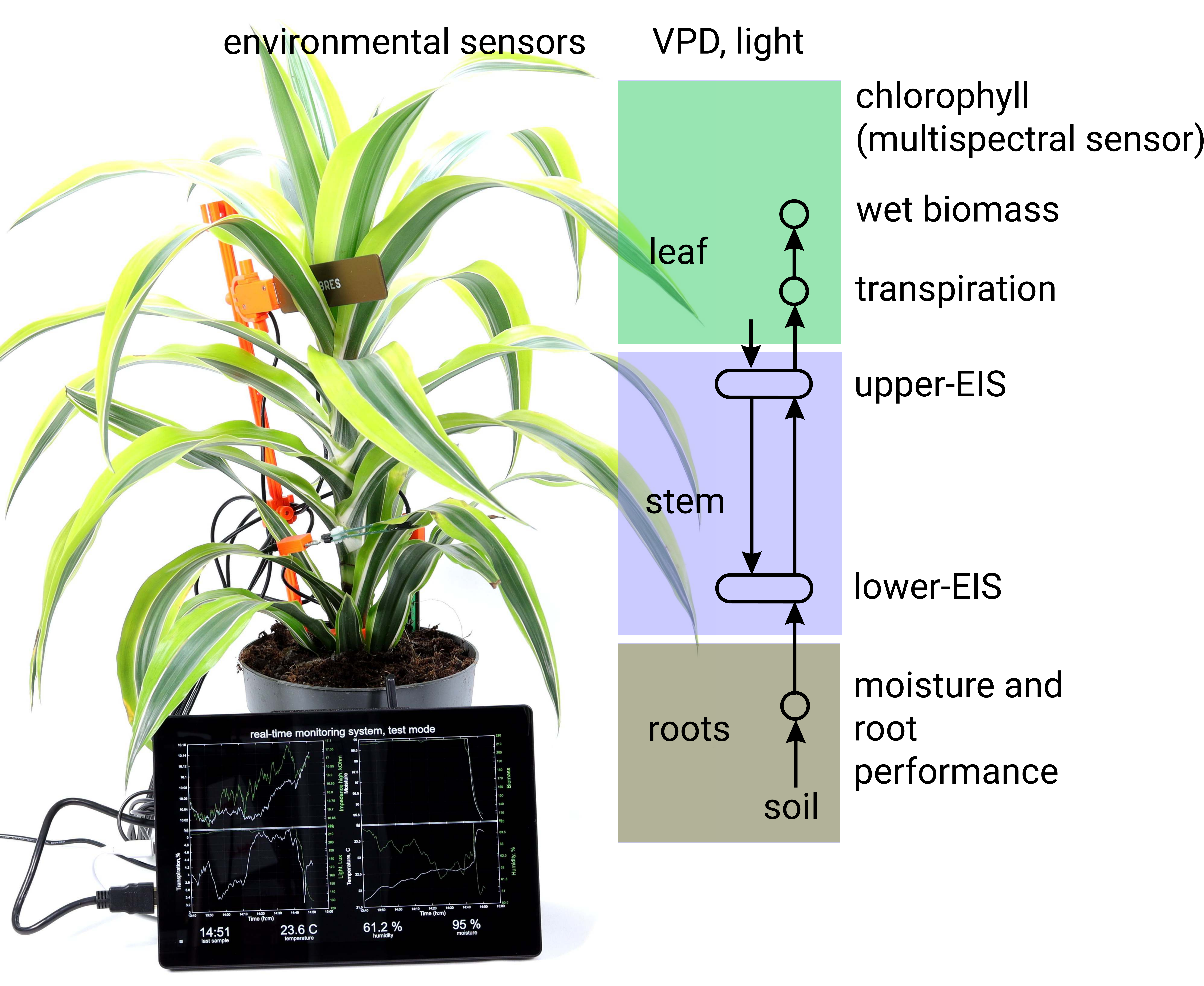}}
\caption{\small The phytosensing system with \textit{Dracaena fragrans}, the hydrodynamic description \cite{kernbach2024Biohybrid} is based on the compartment model \cite{10.1093/jxb/erq018} of fluids transportation between root-, stem- and leaf- areas of plants. Chlorophyll content is estimated by vegetation indices measured with multispectral sensor. \label{fig:BioModel}}
\end{figure}

In this work we follow the hydraulic compartment model \cite{10.1093/jxb/erq018, STEUDLE1997259, 10.1093/jxb/erp352}, see Fig. \ref{fig:BioModel}, transforming it to available sensors data with EIS and dielectric measurements. The hydrodynamic system of transporting fluids in xylem and phloem tissues \cite{10.3389/fpls.2013.00496} is well investigated, from general models \cite{Lambers19,10.1093/jxb/erq018} up to specific elements such as the  mathematical models of vessels network \cite{10.3389/fpls.2021.615457}, theoretical model and measurements with thermal methods \cite{f13040583}, water transfer in roots with NMR measurements \cite{cells13020154}, experimental data of water transport system in woody plants \cite{Costa_2021} and others. An overview of 43 different metrics (27 hydrodynamic, 6 multispectral, 10 environmental) in soil-root, stem, leaf and environmental compartments is shown in Table \ref{tab:stress_management}.  

\begin{table}[htp]
\begin{center}
\caption{\small Overview of 43 synthetic metrics from Sec. \ref{sec:stressDetection}.}
\label{tab:stress_management}
\fontsize{9}{11}\selectfont
\begin{tabular}{p{3.0cm} p{5.0cm}}
\hline \hline
\textbf{Metric} & \textbf{Physiological Meaning} \\ \hline
\multicolumn{2}{c}{\textbf{1. Soil-root compartment (6 parameters)}}\\
\textbf{volumetric:} & $V_{soil}$ (sensor data) \\
$\Delta V_{soil}$=$V_{soil}^{max}-V_{soil}^{min}$ &  Daily root-zone moisture difference \\
\textbf{diurnal:} &  $cV_{soil}$, $\Delta_t V_{soil}$, $c(V_{soil}V_{lo})$\\
\textbf{dynamic:} $\displaystyle R_{root}=$  \newline $\displaystyle=\log_{10}\left(\frac{\Delta V_{soil}}{\Delta V_{lo}}\right)$  &  Root-soil hydraulic resistance, range: [-1..1], $\uparrow$ -- decoupling of soil depletion and stem expansion (root stress, salinity, pathology, or tissue lignification); $\downarrow$ High stem responsiveness; internal stem capacitance buffers canopy transpiration \\
$V_{soil\_leaf}=$ \newline $= \displaystyle \frac{\bar{T} + \bar{V}_{leaf} - 2\bar{V}_{soil}} {\bar{T} + \bar{V}_{leaf} + 2\bar{V}_{soil} }$
& Soil-Leaf Ecohydrological Index, range: [1..-1], $>0$ indicates a high safety margin (optimal plant buffer), $\le0$ signals zero internal water reserves and complete stomatal closure.\\ \hline
\multicolumn{2}{c}{\textbf{2. Stem compartment (8 parameters)}}\\
\textbf{volumetric:} & $V_{lo}$, $V_{up}$ (sensor data), $\Delta V_{lo}$, $\Delta V_{up}$ \\ 
\textbf{diurnal:} & $cV_{lo}$, $cV_{up}$, $\tau(V_{lo}V_{up})$, $c(V_{lo}V_{up})$ \\ 
$\Delta_t V_{stem}=\Delta V_{t}-\Delta V_{t+1}$
& Daily Gradient Amplitude btw. days t and t+1, range: $\pm 4 \sigma$, $\approx 0$ -- steady day-to-day homeostatic balance, otherwise systemic destabilization; high variability -- cumulative stress and xylem cavitation risk.\\
\textbf{dynamic:} ${\Delta zV_{stem}} =$ \newline $ = zV_{lo}-zV_{up}$ & Stem Hydrodynamic Gradient, range: $\pm 4 \sigma$, the relative volume gradient between the stem base and top, $>0$ -- functional root-to-leaf hydraulic link, upward water transport, $<0$ -- gradient inversion, reverse stem-to-root flow. \\  \hline
\multicolumn{2}{c}{\textbf{3. Leaf compartment (7 hydrodynamic, 6 multispectral)}}\\
\textbf{volumetric:} & $V_{leaf}$, $T$ (sensor data)\\
$\Delta V_{leaf}=V_{leaf}^{max}-V_{leaf}^{min}$ & Daily variation of leaf water content\\
\textbf{diurnal:} & $\Delta_t V_{\text{leaf}}$, $\Delta_t B_{leaf}$, $cT$, $cV_{leaf}$, $c(V_{up}V_{leaf})$\\
\textbf{dynamic:} $B_{leaf}=$ & \\ 
$\displaystyle = \frac{ \Delta \bar{V}_{up} - \Delta \bar{T} - \Delta \bar{V}_{leaf}}
{\Delta \bar{V}_{up} + \Delta \bar{T} + \Delta \bar{V}_{leaf} }$ 
& Leaf Water Balance Index, range: [-1..1], hydraulic status of leaf compartment,  $>0$  a water surplus (turgor recovery/recharge), $<0$ denote hydraulic stress or water deficit.\\
\textbf{multispectral:} & NDVI \cite{gitelson1996use}, PRI \cite{GAMON199235}, three-band Vigor Index by Gitelson (GVI) \cite{GITELSON1994286}, 1/R690, 1/R750 \cite{10.1016/S0176-1617(96)80284-7}, R850/R690 \cite{DATT199930} \\ \hline
\multicolumn{2}{c}{\textbf{4. Environment (10 parameters)}}\\
\textbf{diurnal:} & $t_{ext}$, $Li$, $rh$ (sensor data), VPD, $\Delta t_{ext}$, $\Delta Li$, $\Delta rh$, $\Delta_t t_{ext}$, $\Delta_t Li$, $\Delta_t rh$, $c(t_{ext})$, $c(Li)$, $c(rh)$ \\
\hline
\end{tabular}
\end{center}
\end{table}

\subsection{Stress estimators based on diurnal dynamics} 
\label{sec:diurnalDynamics}

\begin{figure}[ht]
\centering
\subfigure{\includegraphics[width=0.49\textwidth]{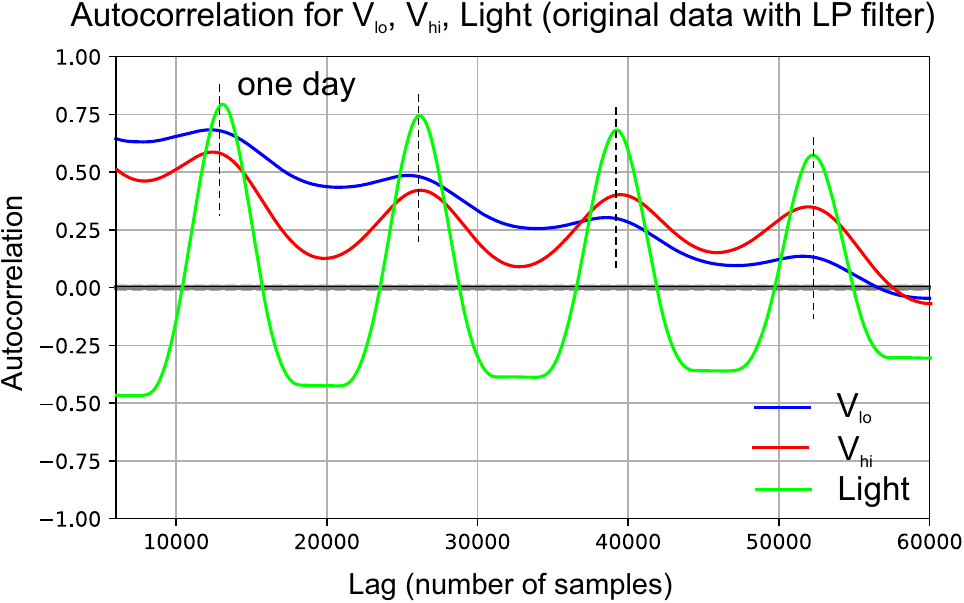}}
\caption{\small Autocorrelation applied to $V_{lo}$, $V_{up}$ and $Li$ dynamics (the setup 1 between 25.10 and 09.11). Maximum of autocorrelation corresponds to lag of 13200 samples (one day). \label{fig:autocorrelation}}
\end{figure}

Periodicity in physiological and environmental time-series reflects plant biological rhythms. As an illustration of this concept, Fig.~\ref{fig:autocorrelation} presents the autocorrelation of $V_{lo}$, $V_{up}$, and $Li$, demonstrating distinct diurnal patterns across both internal physiological dynamics and external conditions. Evaluating the stability of these diurnal cycles allows for the extraction of stress-specific markers \cite{AVELINO2025110733, 10.1007/s44154-022-00040-7}, formalized in the following way. Original dynamics $x[n]$ of physiological and environmental parameters is normalized as z-score 
\begin{equation}
\label{eq:zScore}
z[n]=\frac{x[n]-\mu}{\sigma}, 
\end{equation}  
where $\mu$ and $\sigma$ are mean and stDev calculated either in a rolling window of $lag/2$ size or in the entire range -- rolling or global z-score -- which have different physiological meaning. Representing data as z-scores, e.g. $V_{lo}$, $V_{up}$ as $zV_{lo}$, $zV_{up}$ or $gzV_{lo}$, $gzV_{up}$, removes the trend and clearly depicts a periodical character of data. Calculating the correlation 
\begin{equation}
\label{eq:AutoCorr}
cX=corr(x[n], x[n+lag])
\end{equation}
over physiological and environmental data in a rolling windows, we can characterize their deviations from diurnal rhythms. 

Several plant parameters exhibit co-dependency to each other while keeping diurnal dynamics -- examples are $V_{lo}$ and $V_{up}$ that under normal physiological conditions exhibit a slight relative offset in daily rhythms
\begin{equation}
\label{eq:Vdiff}
\Delta zV_{stem}=zV_{lo}-zV_{up}. 
\end{equation} 
The largest variations occur when $V_{lo}$ and $V_{up}$ are in antiphase, indicating desynchronization of diurnal dynamics between the root–stem and stem–leaf compartments. Similar considerations can be applied to $T$ and $V_{up}$, $V_{soil}$ and $V_{lo}$, $V_{soil}$ and $V_{leaf}$ or pairwise coupling between environmental and physiological parameters.  

To evaluate both the joint amplitude and phase coupling between two physiological time series, we calculate the Cross-Spectral Power (CS-Power), which reflects the shared spectral energy of both signals at the primary diurnal frequency ($f_0 = 1/24\text{ h}^{-1}$). High CS-Power values indicate a strongly synchronized daily rhythm, whereas a reduction in CS-Power highlights periods of dampened systemic activity, such as nocturnal quiescence or stress-induced stomatal closure (e.g., during drought or extreme temperature events). 

To decouple phase consistency from signal amplitude, the magnitude-squared coherence $C_{xy}(f) \in [0, 1]$ is computed across sliding time windows using Welch's spectral estimation method for $X$ and $Y$ signals:
\begin{equation}
cXY(f) = \frac{\left| pXY(f) \right|^2}{pXY(f) \cdot pYY(f)}
\end{equation}
where $pXY(f)$ represents the cross-power spectral density, and $pXX(f)$ and $pYY(f)$ represent the auto-spectral densities of signals $X$ and $Y$, respectively. While $cXY(f)$ strictly quantifies the linearity and phase consistency independent of signal magnitude, CS-Power captures the overall physiological intensity. Spectral analysis is targeted at the primary diurnal harmonic ($f_0 = 1/24\text{ h}^{-1}$). The instantaneous phase difference $\Delta \phi$ (in radians) is extracted as the argument of the cross-spectrum at $f_0$:
\begin{equation}
\Delta \phi = \operatorname{arctan2}\left( \operatorname{Im}(pXY(f_0)), \operatorname{Re}(pXY(f_0)) \right)
\end{equation}
Valid phase shifts are converted into a physiologically interpretable time delay metric ($\tau$, in hours), representing the lag/lead response between the sensors over a 24-hour cycle:
\begin{equation}
\tau = \Delta \phi \cdot \frac{24}{2\pi}
\end{equation}

\begin{figure}[ht]
\centering
\subfigure{\includegraphics[width=0.49\textwidth]{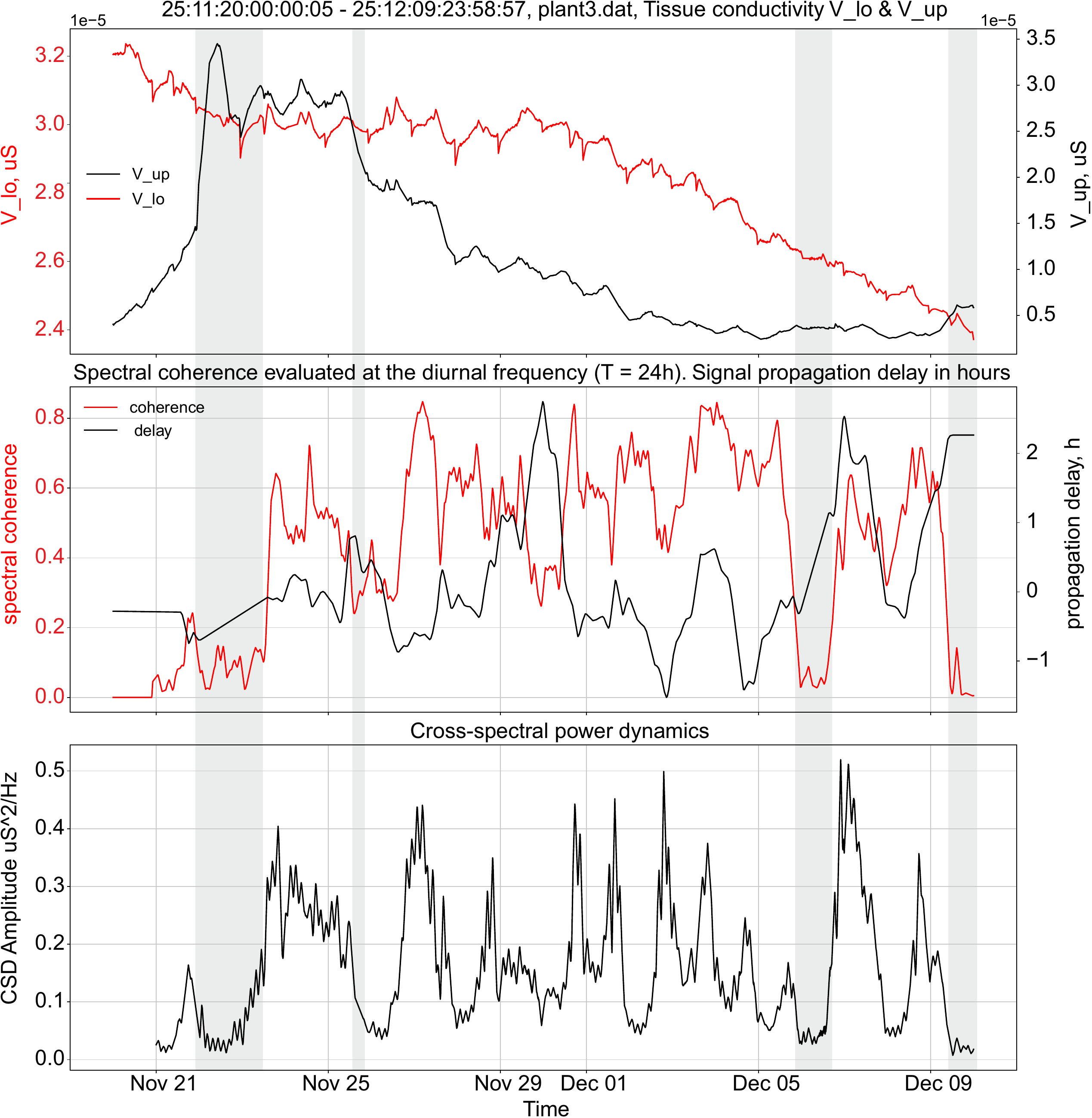}}
\caption{Diurnal cross-spectral and phase analysis of tissue conductivity metrics ($V_{\text{lo}}$ and $V_{\text{up}}$) recorded from the setup 3 over a three-week monitoring period (Nov 20 -- Dec 09). \textbf{Top:} Tissue conductivity at lower ($V_{\text{lo}}$, red) and upper ($V_{\text{up}}$, black) stem zones. \textbf{Middle:} Magnitude-squared spectral coherence ($c(V_{lo}V_{up})$, red) and extracted signal propagation delay ($\tau(V_{lo}V_{up})$, black) evaluated at the primary diurnal harmonic ($T = 24\text{h}$). \textbf{Bottom:} Cross-Spectral Density (CSD) amplitude dynamics ($\mu\text{S}^2/\text{Hz}$), demonstrating daily rhythmic power peaks and systemic amplitude dampening during stress-induced disruptions. Shaded vertical bands highlight distinct stress/night transition intervals.} \label{fig:spectral_dynamics}
\end{figure}

As shown in Fig.~\ref{fig:spectral_dynamics}, diurnal spectral metrics directly characterize plant stress by quantifying the breakdown of physiological synchrony between $V_{\text{lo}}$ and $V_{\text{up}}$. Under normal conditions, high spectral coherence $c(V_{lo}V_{up}) > 0.6$ and strong cross-spectral power peaks reflect synchronized transport processes. However, during systemic stress events -- highlighted by the gray vertical bands -- both metrics drop sharply, accompanied by erratic shifts in propagation delay $\tau(V_{lo}V_{up})$. This sudden signal decoupling and loss of spectral energy between $V_{\text{lo}}$ and $V_{\text{up}}$ (\ref{eq:Vdiff}) serves as a robust, quantifiable marker for the disruption of metabolic homeostasis.

\subsection{Hydrodynamic stress estimators}
\label{sec:bio-model}

\begin{figure}[htp]
\centering
\subfigure{\includegraphics[width=.49\textwidth]{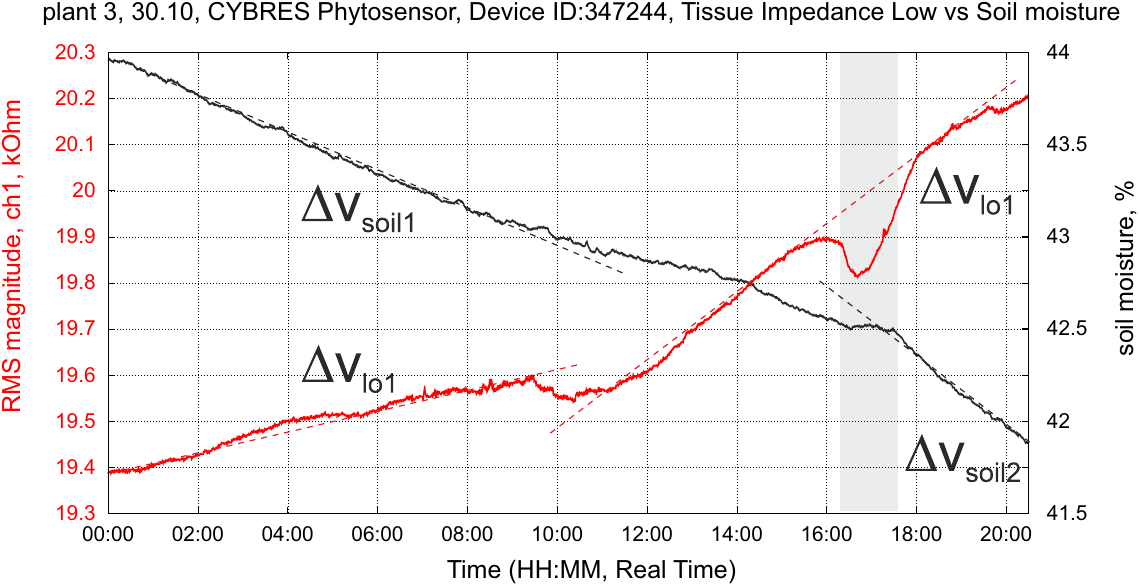}}
\caption{\small Dependency between the tissue impedances $V_{lo}$ and the soil moisture $V_{soil}$. The dynamics has fast (shown by the grey bar) and slow components. \label{fig:ImpLow_vs_Soil_Short}}
\end{figure}

\textbf{(I) Soil and root compartments.} Volumetric parameters of soil moisture $V_{soil}$, water content in the lower and upper parts of the stem $V_{lo}$ and $V_{up}$  hydraulically depend from each other. The soil after irrigation accumulates fluids in the volume $V_{soil}$ as dissolved ionic solutions \cite{10.1093/jxb/erp352}. For simplification, we assume that the main factor that reduces the fluid content in the soil is the consumption by roots -- water uptake during the time $\Delta t$. Considering the dynamics of $V_{soil}$ in Fig. \ref{fig:ImpLow_vs_Soil_Short}, we observe a slow constant decrease of $V_{soil}$, which is in part explained by evaporation from upper soil layers. The evaporation depends on VPD and soil moisture, in the first view we set it to a constant, which can be estimated experimentally.

Fluids from the soil are pumped by osmotic pressure into the stem, where the amount of fluids removed from soil $\Delta V_{soil}=V_{soil1}-V_{soil2}$ is proportional to the amount of fluids increased in the lower part of the stem $\Delta V_{lo}=V_{lo1}-V_{lo2}$:
\begin{equation}
\label{eq:2}
R_{root}=\log_{10}\left(\frac{\Delta V_{soil}}{\Delta V_{lo}}\right).
\end{equation}
$R_{\text{root}}$ quantifies root-soil hydraulic resistance and stem tissue elasticity. An increase in $R_{\text{root}}$ marks a decoupling between soil water depletion and stem volumetric expansion, caused by environmental stress (e.g., salinity, root pathology) or decreased stem elasticity from tissue lignification. Conversely, a reduction in $R_{\text{root}}$ indicates elevated stem responsiveness relative to soil moisture dynamics, induced by high transpirational demand (VPD) or active bark and phloem expansion. Phase timing between $V_{\text{lo}}$ and $V_{\text{soil}}$ signals is critical; Eq. (\ref{eq:2}) must be evaluated during nighttime water recovery. Multiplying $\Delta V_{\text{lo}}$ by the proportionality coefficient $k$ anchors $R_{\text{root}}$ around zero under baseline conditions.

\begin{figure}[htp]
\centering
\subfigure{\includegraphics[width=.49\textwidth]{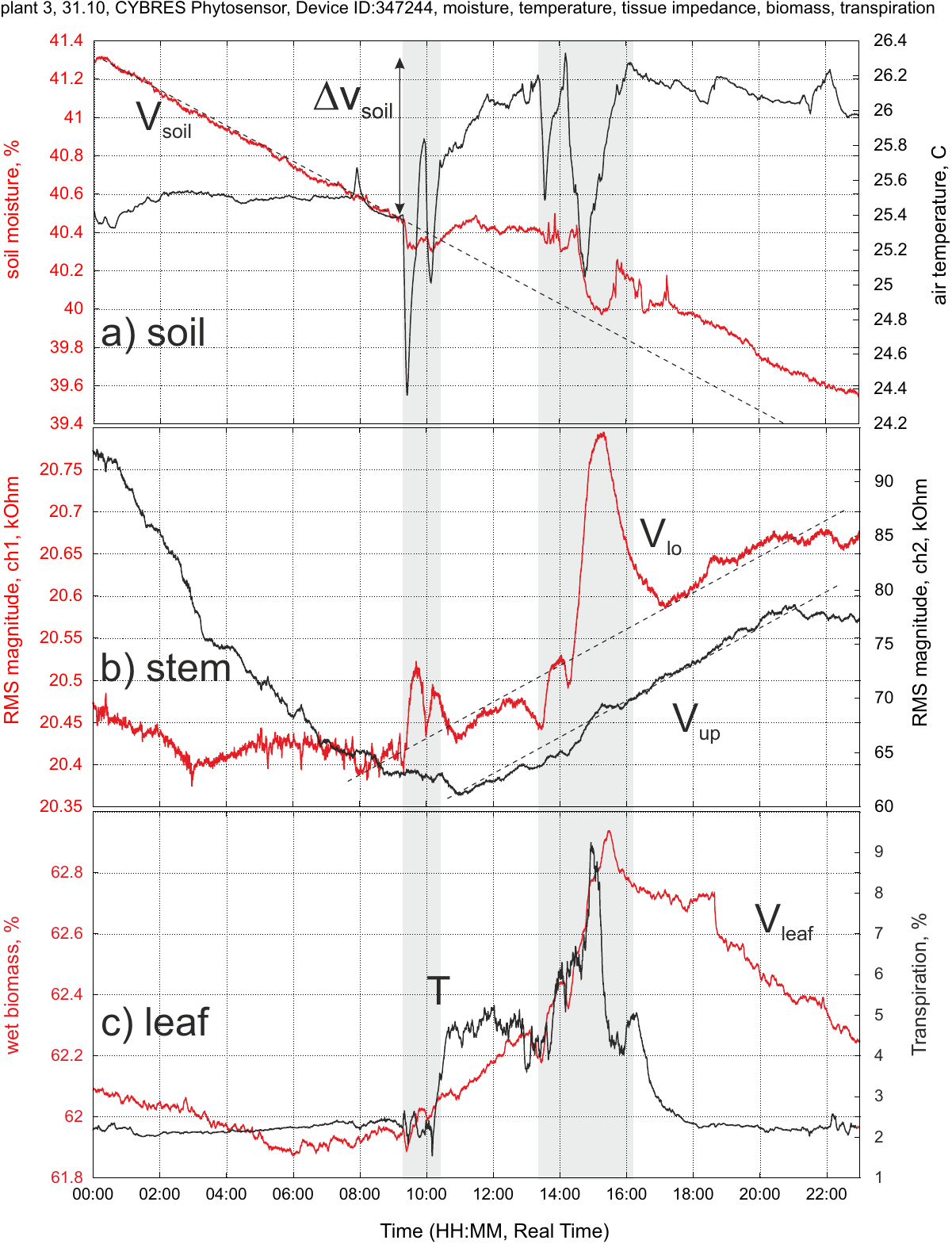}}
\caption{\small Dependency between the tissue impedances $V_{lo}$, $V_{up}$, the soil moisture $V_{soil}$, transpiration $T$ and $V_{leaf}$. The dynamics has fast (shown by grey bars) and slow components, exemplifying the expressions (\ref{eq:2}) and (\ref{eq:3}). \label{fig:ImpLow_vs_Soil_All}}
\end{figure}

Another metric of the root compartment is the ecohydrological coupling $V_{soil\_leaf}$ between soil and canopy water availability, expressed by $T$ and $V_{leaf}$, see Fig. \ref{fig:ImpLow_vs_Soil_All}. It provides a holistic assessment of whole-plant hydraulic safety margins and water stress:
\begin{equation}
\label{eq:3}
V_{soil\_leaf}=V_{sl}=\frac{\bar{T} + \bar{V}_{leaf} - 2\bar{V}_{soil}} {\bar{T} + \bar{V}_{leaf} + 2\bar{V}_{soil} },
\end{equation}
where $\bar{T}$, $\bar{V}$ are normalized in [-1..1] range.
$V_{\text{soil\_leaf}} > 0$ represent a hydraulic surplus where soil water availability ($2V_{\text{soil}}$) exceeds total canopy demand ($T + V_{\text{leaf}}$), maintaining full leaf turgor, open stomata, and maximum photosynthesis with zero cavitation risk. Values near zero $V_{\text{soil\_leaf}} \approx 0$ reflect a dynamic equilibrium with steady-state plant hydraulics. Conversely, negative values ($V_{\text{soil\_leaf}} < 0$) indicate critical depletion of internal canopy reserves, triggering protective stomatal closure to prevent xylem cavitation and hydraulic collapse.

\begin{figure}[ht]
\centering
\subfigure[\label{fig:ImpLow_vs_ImpHigh1}]{\includegraphics[width=.49\textwidth]{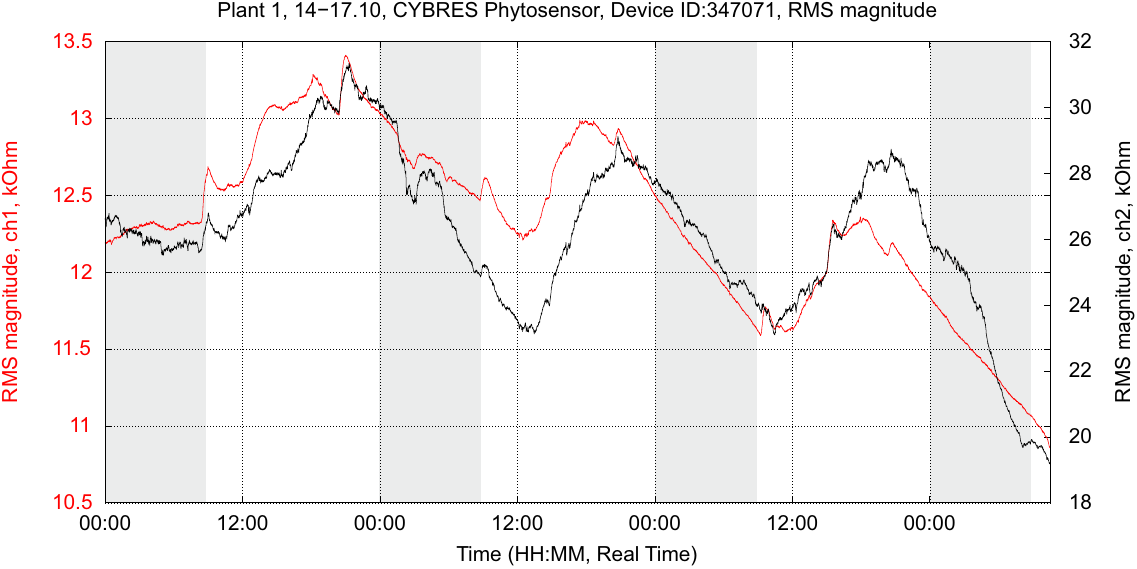}}
\subfigure[\label{fig:ImpLow_vs_ImpHigh2}]{\includegraphics[width=.49\textwidth]{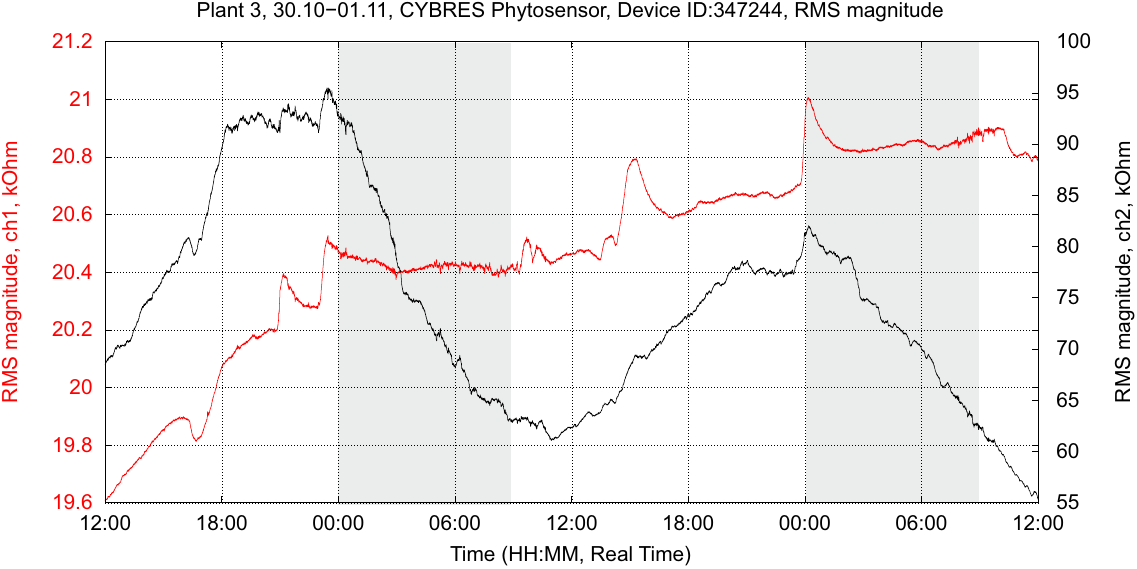}}
\caption{\small Dependency between tissue impedances in lower $V_{lo}$ and upper positions $V_{up}$, the plant 3 has a water deficit stress, exemplifying the expressions (\ref{eq:3}). \label{fig:ImpLow_vs_ImpHigh}}
\end{figure}

\textbf{(II) Stem compartment.} The plant stem functions as a porous medium capable of buffering fluid volume ($V_{\text{stem}}$) based on the balance between lower influx ($V_{\text{lo}}$) and upper efflux ($V_{\text{up}}$) proxies. The dynamics of $V_{\text{stem}}$ under contrasting physiological states are illustrated in Fig.~\ref{fig:ImpLow_vs_ImpHigh}. Under well-watered conditions with prominent circadian rhythms (Fig.~\ref{fig:ImpLow_vs_ImpHigh1}), $V_{\text{lo}}$ and $V_{\text{up}}$ exhibit synchronized dynamics: nocturnal root pressure replenishes tissue water content, while diurnal transpiration and photosynthesis deplete it, maintaining a relatively constant baseline for $V_{\text{stem}}$. Conversely, under water stress (Fig.~\ref{fig:ImpLow_vs_ImpHigh2}, supported by low soil moisture in Fig.~\ref{fig:ImpLow_vs_Soil_All}), circadian rhythmicity is disrupted, resulting in a progressive decline in stem fluid accumulation.

Analytical representations of $V_{\text{stem}}$ has two formulations. \textit{Normalized differential storage} is defined in Eq.~(\ref{eq:Vdiff}) as the z-scored difference between lower and upper sensor signals. Applying a rolling z-score ($\Delta zV_{\text{stem}}$) isolates short-term diurnal fluctuations, whereas a global z-score ($\Delta gzV_{\text{stem}}$) highlights long-term baseline trends in fluid transport coupling. \textit{Hydrodynamic gradient shift} is calculated over a 24-hour window to isolate daily physiological changes and quantify dynamic shifts in internal water storage:
\begin{equation}
\label{eq:3a}
\Delta_t V_{\text{stem}} = \Delta_t zV_{stem} - \Delta_{t-1} zV_{stem}
\end{equation}
where $\Delta_t zV_{stem}$ and $\Delta_{t-1} zV_{stem}$ represent physiological states measured exactly 24 hours apart. This metric quantifies stem tissue turgor recovery and moisture redistribution mediated by root uptake \cite{j.1469-8137.2011.04039.x, 10.1029/2024WR037719}. Persistent non-zero values of $\Delta_t V_{\text{stem}}$ indicate cumulative water debt and circadian desynchronization between root uptake and foliar transpiration.

\begin{figure}[htp]
\centering
\subfigure{\includegraphics[width=.49\textwidth]{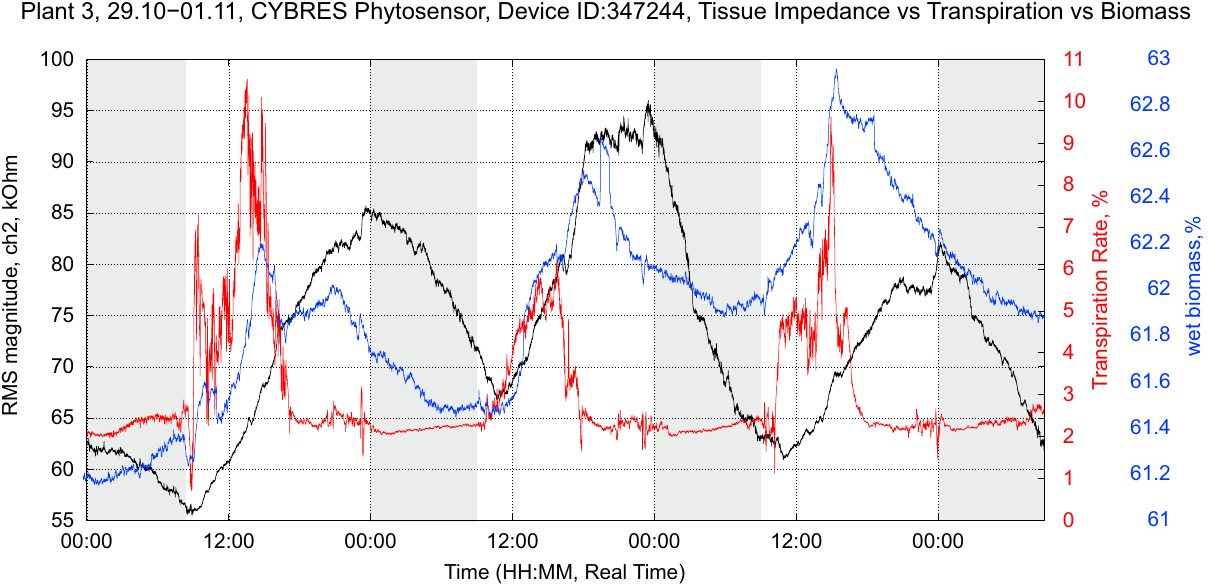}}
\caption{\small Dependency between tissue impedances in upper positions $V_{up}$, transpiration $T$ and leaf biomass $V_{leaf}$. \label{fig:ImpHigh_vs_Transpiration_vs_Biomass_plant3}}
\end{figure}

\textbf{(III) Leaf compartments.} Information for the leaf area is delivered by $V_{up}$, transpiration $T$, leaf biomass $V_{leaf}$, spectral EIS and optical multispectral sensors. Fig. \ref{fig:ImpHigh_vs_Transpiration_vs_Biomass_plant3} shows the circadian dynamics of $V_{up}$, $T$ and $V_{leaf}$, which are shifted in relation to each other, demonstrating their co-independent character. 

According to the compartment model, fluids in the upper part of the stem $V_{up}$ are transferred into the leaf area used for transpiration $T$, water uptake $V_{leaf}$ and photosynthetic activities, the balance $B_{leaf}$ can be written as: 
\begin{equation}
\label{eq:4b}
\Delta V_{up} \geq \Delta T + \Delta V_{leaf} 
\end{equation} 
or 
\begin{equation}
\label{eq:4c}
B_{leaf}=\frac{ \Delta \bar{V}_{up} - \Delta \bar{T} - \Delta \bar{V}_{leaf}}
{\Delta \bar{V}_{up} + \Delta \bar{T} + \Delta \bar{V}_{leaf} } 
\end{equation} 
where $\Delta \bar{T}$ and $\Delta \bar{V}$ are normalized in [0..1] range (or z-normalized).   

Similarly to $V_{soil}$, we can use a relative dynamics of $V_{leaf}$ for a direct volumetric characterization:   
\begin{equation}
\label{eq:4a}
V_{leaf}=Max(V_{leaf})-Min(V_{leaf}),
\end{equation} 
calculated in a rolling windows of \textit{lag} size. The $V_{leaf}$ reads in \% to a maximal value of the sensor, thus $\Delta V_{leaf}$ is also calculated \% of wet biomass. The mean of $\Delta V_{leaf}$ calculated over a long period (e.g. 7 days) can be considered as a typical value for the monitored plant. Similarly to (\ref{eq:3a}), $\Delta_t V_{\text{leaf}}$ and $\Delta_t B_{leaf}$ can be defined to indicate circadian variation in the leaf area. 

\begin{figure}[htp]
\centering
\subfigure{\includegraphics[width=.49\textwidth]{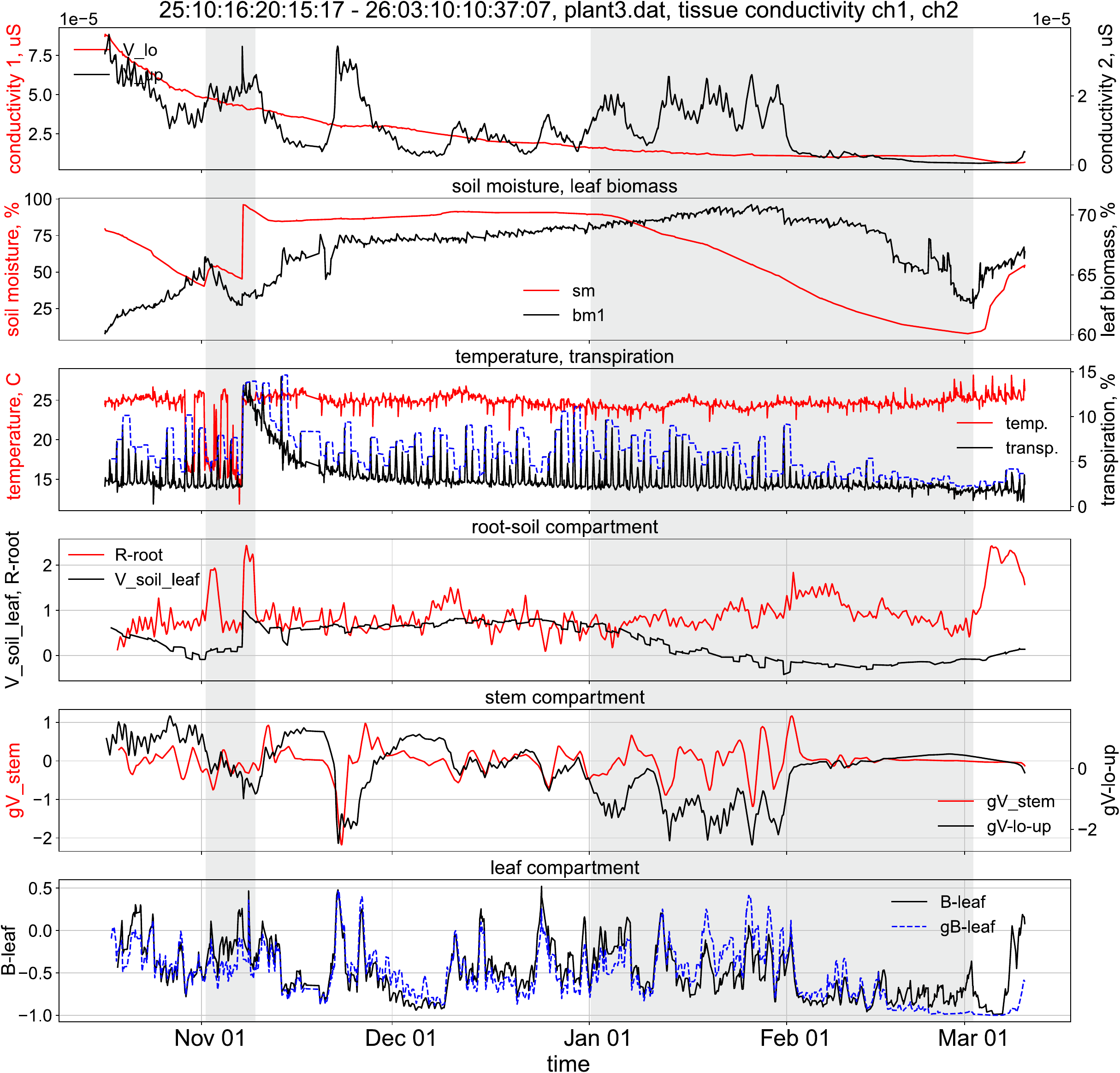}}
\caption{\small Overview of dependencies between raw physiological data and synthetic indices. The gray region marks the cessation of irrigation and progressive water deficit stress, which becomes most pronounced starting February 1 (see Table \ref{tab:multistress}). \label{fig:overviewHydrodynamics}}
\end{figure}

Overview of dependencies between raw data and different synthetic physiological indices (\ref{eq:2})-(\ref{eq:3}) are shown in Fig. \ref{fig:overviewHydrodynamics}.

\subsection{Multispectral stress estimators}

Information in leaf compartment is also provided by the multispectral sensor, which continuously measures a leaf reflectance $R$ between 405nm (R405) and 850nm (R850). General idea is that the leaf reflectance changes with chlorophyll levels: it is proportional to the vegetation indices 1/R700, 1/R550 \cite{10.1016/S0176-1617(96)80284-7}, R850/R690 \cite{DATT199930} and can be used to quantify chlorophyll content, which is crucial for assessing plant health, stress, and productivity. Vegetation indices are compatible with the hydrodynamic model -- deviations in the hydrodynamic systems is also reflected as deviation in the chlorophyll content.  

In the analysis, all spectral channels can be used, e.g. by following \cite{10.1186/s13007-022-00927-6}, or only one or two spectral channels (e.g. 555nm, 690nm, 750nm or 850nm channels -- overview can be found in \cite{10.1093/jxb/erv270}, this approach is utilized in most publications on measuring chlorophyll level with ams OSRAM sensors \cite{s25072198, 10.3390/agronomy12051174, 10.3389/fpls.2025.1546373}. 

\begin{figure}[htp]
\centering
\subfigure{\includegraphics[width=.49\textwidth]{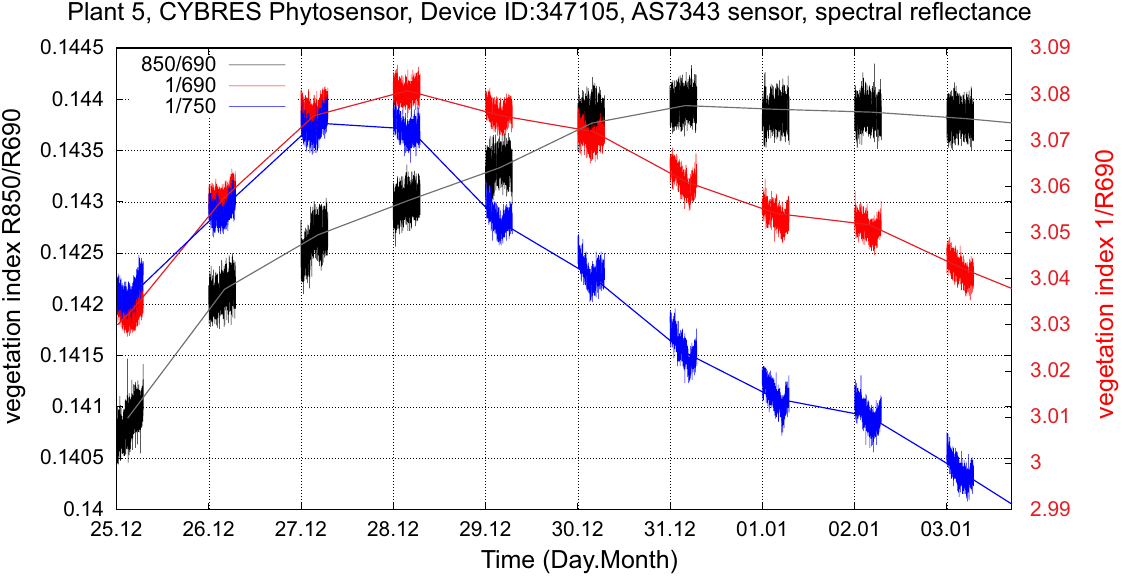}}
\caption{\small Dynamics of vegetation indices 1/R690, 1/R750 (normalized based on spectra, not calibrated) and R850/R690 (in sensor counts, not calibrated) correlated with imposed stress in the setup 5. Piecewise interpolation of spectral channels during the night time. \label{fig:optical_continuous3}}
\end{figure}

Channels 690nm (680--700nm) and 750nm (735--755nm) represent the 'red edge', its position and steepness correlate strongly with chlorophyll content. Fig. \ref{fig:optical_continuous3} shows the dynamics of the 1/R690, 1/R750  indices. Additionally we can use R850/R690, which is also correlated with the induced stress in the setup 5. Generally, different plant species, soil and growth conditions are measured by different spectral wavelengths and their combinations \cite{10.1093/jxb/erv270}, in this work we use 1/R690, 1/R750 R850/R690 as most common indices.

\section{Learning and Predicting Plant Dynamics from Historical Context}
\label{sec:re-evaluation}

Assessing plant health from time-series requires integrating both immediate physiological responses and long-term context; this leads us to adopt an autoencoder architecture \cite{kramer1991nonlinear}, as it effectively learns baseline representations of unannotated physiological dynamics. First, it maps high-dimensional time-series into a low-dimensional latent space where diurnal cycles condense into closed trajectories representing physiological homeostasis. Any trajectory divergence relative to the multi-week baseline signals a disruption in normal metabolic activity. Second, the model's capacity to reconstruct and predict physiological parameters indicates that it has captured the underlying plant dynamics. Consequently, the reconstruction error reflects deviations from this learned nominal state. In this unified approach, physiological stress is detected through both trajectory displacement in the latent space and elevated reconstruction errors.

While generative architectures (e.g., Diffusion Models, TimeGAN) excel at modeling complex joint probability distributions, their iterative sampling introduces high computational latency and lacks an explicit, low-dimensional phase space. Conversely, the decoupled Transformer VAE–Predictor framework provides an optimal trade-off: it compresses multi-sensor data into a latent manifold ($z$) suitable for real-time tracking and inter-organ phase coherence analysis. We evaluate three autoencoder paradigms: Variational (VAE) \cite{kingma2019introduction}, Long Short-Term Memory (LSTM) \cite{hochreiter1997long}, and Transformer-based \cite{vaswani2017attention} autoencoders. 

\begin{figure}[htp]
\centering
\subfigure{\includegraphics[width=.49\textwidth]{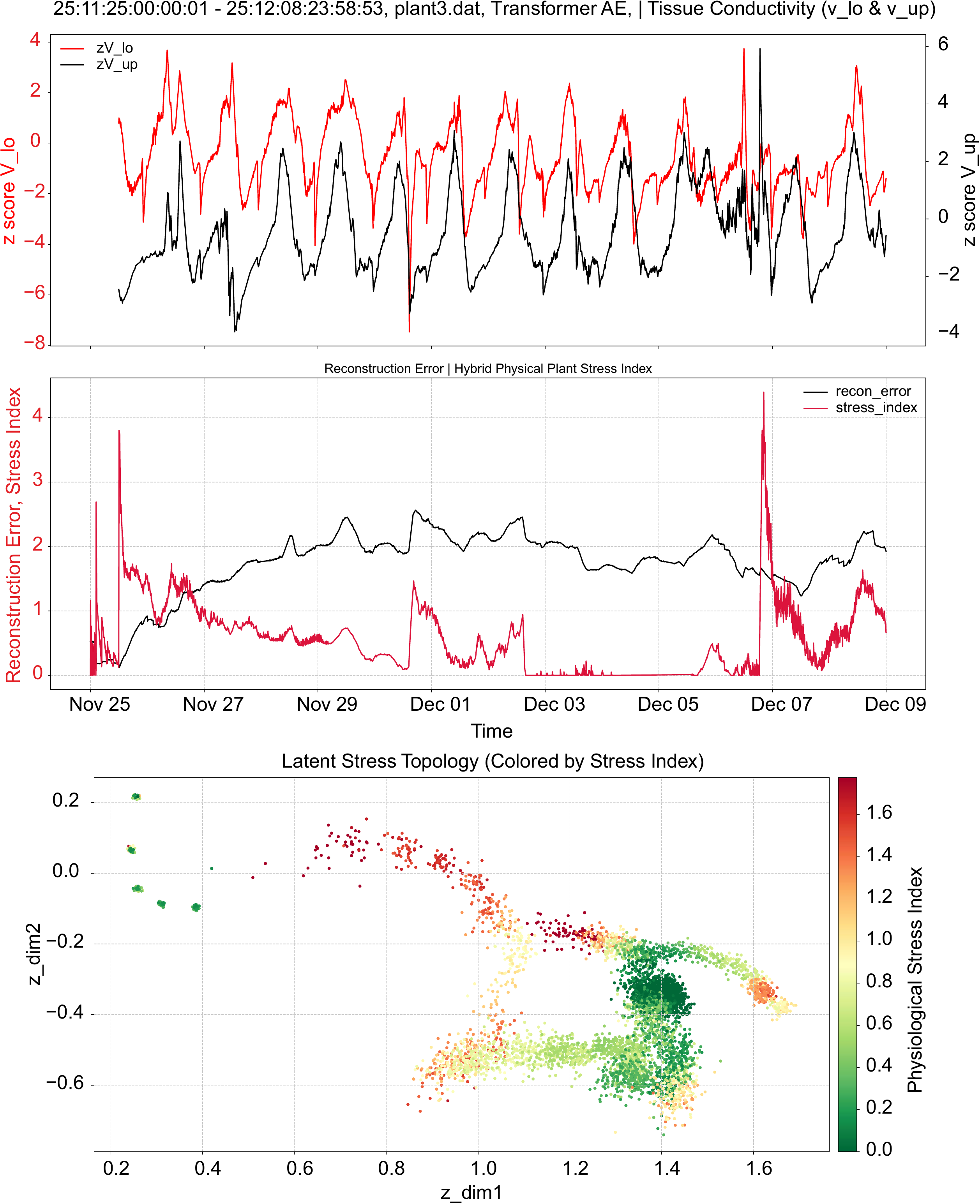}}
\caption{\small Transformer Autoencoder evaluation and latent space topology for physiological stress quantification (setup 3, Nov 25 – Dec 09). \textbf{Top:} Normalized z-score time series of lower ($zV_{\text{lo}}$, red) and upper ($zV_{\text{up}}$, black) stem tissue conductivity channels. \textbf{Middle:} Temporal dynamics of model reconstruction error (black) alongside the physiological stress index ($\text{PPSI}$, red), illustrating distinct stress spikes around Nov 25 and Dec 07. \textbf{Bottom:} Two-dimensional latent space topology ($z\_dim1$ vs. $z\_dim2$) generated by the Transformer AE, colored by the PSI (green representing homeostasis; dark red representing severe stress divergence).} \label{fig:transformer_ae_stress}
\end{figure}

To quantify physiological stress, we integrate two complementary signals derived from the autoencoder: the latent space trajectory displacement ($\Delta Z$) and the signal reconstruction error ($e_{\text{rec}}$). The Euclidean distance between the current latent representation $Z(t)$ and the baseline diurnal attractor $Z_{\text{base}}(t)$ computed over a multi-week reference period of healthy homeostasis $\Delta Z(t) = \Vert{} Z(t) - Z_{\text{base}}(t) \Vert{}_2$. The reconstruction rrror ($e_{\text{rec}}(t)$) measures the deviation between the observed bio-signal $X(t)$ and the model's predicted/reconstructed output $\hat{X}(t)$: $e_{\text{rec}}(t) = \Vert{} X(t) - \hat{X}(t) \Vert{}_2$. Physiological Stress Index combines both components into a unified, scale-invariant index, each metric is standardized ($z$-score normalized) relative to its historical baseline distribution during normal conditions:
\begin{equation}
\label{eq:stress_definition}
\text{PSI}(t) = \alpha \cdot \frac{\Delta Z(t) - \mu_Z}{\sigma_Z} + (1 - \alpha) \cdot \frac{e_{\text{rec}}(t) - \mu_e}{\sigma_e},
\end{equation} 
where:$\mu_Z$ and $\sigma_Z$ denote the mean and standard deviation of latent displacements under baseline conditions. $\mu_e$ and $\sigma_e$ denote the mean and standard deviation of reconstruction errors under baseline conditions, $\alpha \in [0, 1]$ is a weighting parameter balancing the contributions of latent phase shifts and signal prediction errors. 

To translate the continuous values of the PSI into actionable operational states, we define a three-tier z-score thresholding scheme based on baseline statistical dispersion ($\sigma$):
\begin{equation}
\text{State}(t) = 
\begin{cases} 
\text{{Green}}, & \text{if } \text{PSI}(t) \le 2.0 \\ 
\text{{Yellow}}, & \text{if } 2.0 < \text{PSI}(t) \le 3.0 \\ 
\text{{Red}}, & \text{if } \text{PSI}(t) > 3.0 
\end{cases}
\end{equation}
The Green zone ($\text{PPSI} \le 2.0$) corresponds to normal diurnal physiological oscillations. The Yellow zone ($2.0 < \text{PPSI} \le 3.0$) captures early, reversible physiological strain, providing an actionable window for intervention. The Red zone ($\text{PPSI} > 3.0$) indicates severe disruption of metabolic dynamics exceeding the $3\sigma$ confidence interval of the baseline distribution.

To avoid masking persistent physiological strain, baseline statistics ($\mu_Z, \sigma_Z, \mu_e, \sigma_e$) are computed globally over the entire multi-week reference homeostatic period rather than using a short rolling window. Furthermore, while Mahalanobis distance or non-parametric quantile thresholds can capture asymmetric non-Gaussian stress distributions, the standardized global Z-score combination provides a computationally efficient, scale-invariant approximation of multi-organ strain.

The performance of the Transformer Autoencoder in mapping physiological states is illustrated in Fig.~\ref{fig:transformer_ae_stress}. While raw normalized conductivity channels ($zV_{\text{lo}}$ and $zV_{\text{up}}$, top panel) record complex diurnal fluctuations, the ($\text{PPSI}$) effectively isolates physiological anomalies -- such as the pronounced stress events observed on Nov 25 and Dec 07 -- outperforming standard reconstruction error dynamics. In the latent space, healthy homeostatic dynamics form dense, low-stress clusters (green), whereas stress-induced metabolic disruptions force the trajectory into distinct high-stress topological regions (red).

\textbf{Stress Prediction.} To extend stress detection to multi-step forecasting over a horizon $H$, we evaluate two temporal sequence models: LSTM and Transformer-based architectures. These models are trained to predict autoregressively within the latent space. At time step $t$, using a sequence of past latent states $Z_{t-\text{lag}:t}$, the model predicts future latent states and stress indices, forming a trajectory vector $\hat{\mathcal{F}}_t = \{\hat{Z}_{t+h}, \widehat{\text{PPSI}}_{t+h}\}_{h=1}^{H}$. Aggregating these trajectories across time steps yields a forecast tensor $\mathbf{F} \in \mathbb{R}^{N \times H \times D}$, where $N$ is the sequence length, $H$ is the forecast horizon ($96\,\text{hours}$ at $15\text{-minute}$ resolution), and $D$ contains the latent dimensions and stress indicators.

\begin{figure}[htp]
\centering
\subfigure{\includegraphics[width=.49\textwidth]{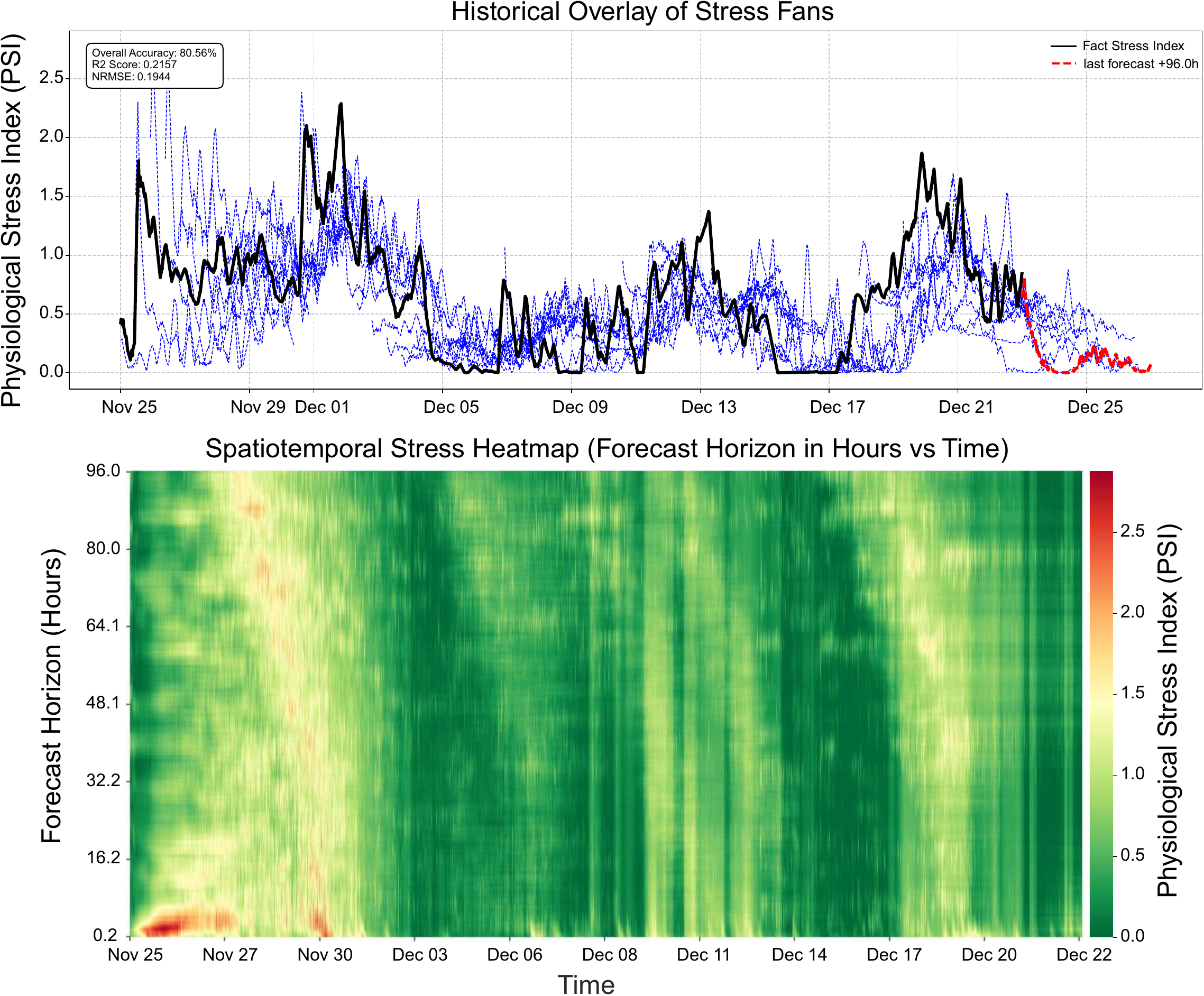}}
\caption{\small Multi-step predictive modeling of physiological stress using forecast fans and spatiotemporal horizon mapping. \textbf{Top:} Historical overlay of predicted stress trajectories (blue dashed lines representing 96-hour forecast fans; red dashed line indicating the latest forecast window) against ground-truth continuous measurement (\textit{Fact Stress Index}, solid black line), achieving an overall accuracy of 80.56\%. \textbf{Bottom:} Spatiotemporal stress heatmap mapping the evolution of projected Physiological Stress Index ($\text{PSI}$) values across the forecast horizon ($0.2$ to $96.0$ hours) over time, highlighting severe stress accumulation in late November and secondary peaks in mid-December.} \label{fig:stress_forecast_fans} 
\end{figure}

The forecast tensor allows analyzing stress dynamics via phase-space trajectories and spatiotemporal heatmaps, see Fig. \ref{fig:stress_forecast_fans}. To evaluate predictive accuracy across all forecasts, we calculate the normalized root mean square error ($\text{NRMSE}$) and coefficient of determination ($R^2$):
\begin{equation}
\text{NRMSE} = \frac{\sqrt{\frac{1}{N_{\text{eval}}} \sum_{i=1}^{N} \sum_{h=1}^{H} \left( \text{PSI}_{i+h} - \widehat{\text{PSI}}_{i, h} \right)^2}}{\max(\text{PSI}) - \min(\text{PSI})},
\end{equation}
where $N_{\text{eval}}$ is the total number of evaluated forecast-fact pairs. 

The predictive accuracy of the evolvable DT engine across multi-step forecast horizons is evaluated in Fig.~\ref{fig:stress_forecast_fans}. As shown in the top panel, the overlapping autoregressive trajectory projections (blue dashed forecast fans) closely follow the actual physiological stress dynamics (\textit{Fact Stress Index}, black line), achieving an overall classification accuracy of 80.56\% over a 96-hour horizon ($R^2 = 0.2157$, $\text{NRMSE} = 0.1944$). The corresponding spatiotemporal heatmap (bottom panel) illustrates how stress propagation develops across future time steps ($0.2$–$96.0$ hours): elevated stress states (red/yellow regions around Nov 25–30 and Dec 18–21) manifest early in the short-term horizon before spreading across extended forecast windows. This continuous horizon mapping enables the digital twin to anticipate metabolic disruptions up to 4-7 days in advance.

\textbf{Data Aggregation and LLM-Guided Diagnostics.} Rather than feeding all 92 data channels (49 raw sensor streams and 43 synthetic metrics from Table~\ref{tab:stress_management}) into a single monolithic latent space, the digital twin employs a compartmental aggregation scheme (Table~\ref{tab:latent_spaces}). Input streams are partitioned by plant anatomy and environmental forcing into four primary baseline modules: Soil--Root ($\mathbf{Z}_{\text{root}}$), Stem ($\mathbf{Z}_{\text{stem}}$), Leaf \& Canopy ($\mathbf{Z}_{\text{leaf}}$), and Exogenous Environment ($\mathbf{Z}_{\text{env}}$).

To enable autonomous anomaly explanation, the framework integrates a closed-loop co-pilot~\cite{Kernbach_LLM26} with a Scout Agent. When a state divergence occurs in baseline modules, the Scout Agent formulates a diagnostic hypothesis and selects a task-specific sub-feature mask from the 75 channels. This dynamic subset is aggregated into a dedicated diagnostic space ($\mathbf{Z}_{\text{diag}}$) to isolate the target anomaly, evaluate state metrics, synthesize etiologically transparent explanations, and suggest actionable interventions.

\begin{table}[htbp]
\centering
\caption{Hierarchical Compartmental Data Aggregation Scheme and Autonomous Co-Pilot Diagnostic Spaces in the Digital Twin.}
\label{tab:latent_spaces}
\fontsize{8}{9.5}\selectfont
\setlength{\tabcolsep}{3pt}
\begin{tabular}{p{2.3cm} p{3.2cm} p{2.5cm}}
\hline \hline
\textbf{Compartment \& Latent Space} & \textbf{Sensory \& Synthetic Data Streams} & \textbf{Target Physiological / Agentic Focus} \\ \hline
\textbf{1. Soil--Root} \newline ($\mathbf{Z}_{\text{root}}$) & 
\textit{Sensory:} $V_{\text{soil}}$, $P_{\text{root}}$. \newline 
\textit{Synthetic:} $\Delta V_{\text{soil}}$, $cV_{\text{soil}}$, $\Delta_t V_{\text{soil}}$, $c(V_{\text{soil}}V_{\text{lo}})$, $R_{\text{root}}$. & 
Water extraction kinetics, rhizospheric resistance, and root pressure dynamics. \\ \hline
\textbf{2. Stem} \newline ($\mathbf{Z}_{\text{stem}}$) & 
\textit{Sensory:} $V_{\text{lo}}$, $V_{\text{up}}$. \newline 
\textit{Synthetic:} $\Delta V_{\text{lo}}$, $\Delta V_{\text{up}}$, $cV_{\text{lo}}$, $cV_{\text{up}}$, $\tau(V_{\text{lo}}V_{\text{up}})$, $c(V_{\text{lo}}V_{\text{up}})$, $\Delta_t V_{\text{stem}}$, $\Delta zV_{\text{stem}}$. & 
Xylem fluid dynamics, signal propagation delay, stem water capacitance, and cavitation risk. \\ \hline
\textbf{3. Leaf \& Canopy} \newline ($\mathbf{Z}_{\text{leaf}}$) & 
\textit{Sensory:} $T$, $V_{\text{leaf}}$. \newline 
\textit{Synthetic:} $\Delta V_{\text{leaf}}$, $\Delta_t V_{\text{leaf}}$, $\Delta_t B_{\text{leaf}}$, $cT$, $cV_{\text{leaf}}$, $c(V_{\text{up}}V_{\text{leaf}})$, $B_{\text{leaf}}$, $NDVI$, $PRI$, GVI, $1/R_{690}$, $1/R_{750}$, $R_{850}/R_{690}$. & 
Stomatal transpiration, turgor regulation, photosynthetic pigment degradation, and PSII status. \\ \hline
\textbf{4. Environmental Forcing} \newline ($\mathbf{Z}_{\text{env}}$) & 
\textit{Sensory:} $Li$ (PAR), $VPD$ ($T_{\text{air}}$, $RH_{\text{air}}$). \newline 
\textit{Synthetic:} $DLI$, $\Delta VPD$. & 
Exogenous atmospheric vapor deficit and radiative demand (driving force). \\ \hline
\textbf{5. Autonomous Diagnostic Space} \newline ($\mathbf{Z}_{\text{diag}}$) & 
\textit{Inputs:} Dynamic sub-feature mask selected from all data channels by the Scout Agent. & 
Ad-hoc, problem-specific aggregation to isolate anomaly drivers. \\ \hline \hline
\end{tabular}
\end{table}

\section{Validation with experimental setups}
\label{sec:integrationBioAI}

To validate the framework, we applied seven different stress conditions, which are explored in \cite{Buss23, kernbach2024Biohybrid, kernbach2026Ozone} -- water deficit, low light, distortions of environmental diurnal rhythms, salt stress, mechanical damage, \ce{H_2O_2}, and low temperature -- to setups 1–5 (see Table \ref{tab:multistress}). The stressors varied in duration and intensity; for instance, low temperature conditions and mechanical damage were applied only for short durations, whereas water deficit and low light (due to winter conditions) were applied for 6–8 weeks in the second part of the experiments (starting in January).

\begin{figure*}[htp]
\centering
\subfigure{\includegraphics[width=1.\textwidth]{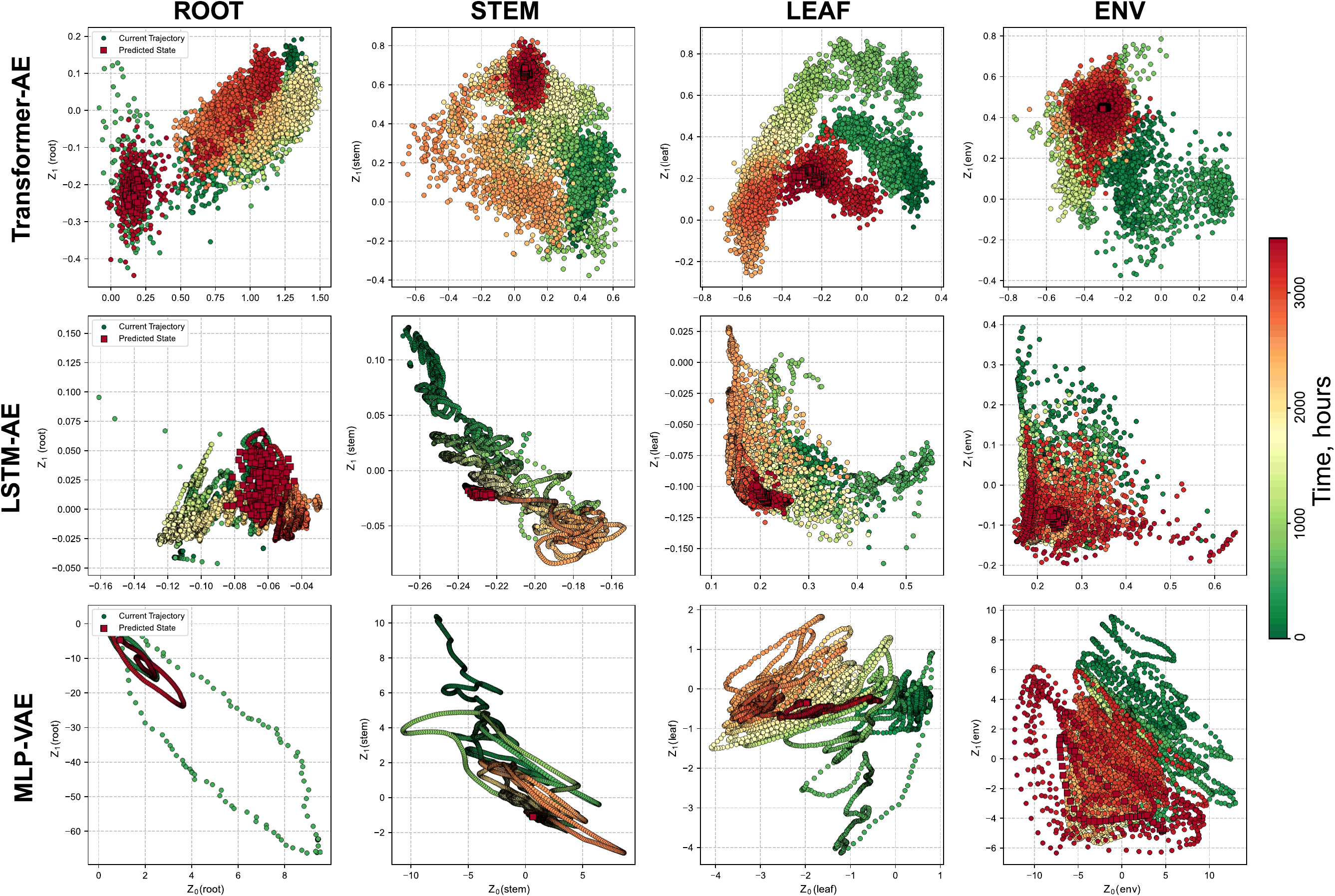}}
\caption{\small Comparative Latent Phase-Space Topology Across Sub-Twins and Autoencoder Architectures.
Top-to-bottom: Transformer-AE, LSTM-AE, and MLP-VAE. Left-to-right: Root, Stem, Leaf, and Environment (ENV) sub-twins (all samples, the setup 3). Circular markers represent current physiological states; square markers denote predicted states over a $+168\text{h}$ forecast horizon. Point color maps to the time steps in Fig.~\ref{fig:overviewHydrodynamics}, with dark red marking the severe stress period after February 1. High-stress states exhibit reduced phase velocity and form compact clusters in the latent space.  \label{fig:ae_comparison} 
}
\end{figure*}

\begin{table}[h]
\begin{center}
\caption{\small Applied multi-stress conditions in different setups. \label{tab:multistress}}
\fontsize {9} {10} \selectfont
\begin{tabular}{
p{1.5cm}@{\extracolsep{3mm}}
p{1.1cm}@{\extracolsep{3mm}}
p{0.8cm}@{\extracolsep{3mm}}
p{1.2cm}@{\extracolsep{3mm}}
p{2.5cm}@{\extracolsep{3mm}}
}\hline \hline
stressors & setup & duration & intensity & primary reaction     \\\hline
diurnal   & 1,2,3,4,5 & 12 w  & low  &                      \\
low light & 1,2,3,4,5 & 12 w  & low  &                      \\
low light & 1,2       & 1 w  & high  &                      \\
low temp. & 1,2,4     & 4 w  & 20min/d & $\Delta V_{lo}$, $\Delta V_{soil}$\\
water def.& 3         & 5 w & low    &  $P_{roots}$, C$V_{lo}$, $V_{soil}$\\
water def.& 3,4       & 4 w  & high  &  $P_{roots}$, C$V_{lo}$, $V_{soil}$\\
\ce{H_2O_2}& 5        & 2 w  & 0.1\% &                      \\
\ce{NaCl} & 3         & 4 w  & 3g/L  &  all ionic parameters                    \\
mechanic  & 2,4       & 2 w  &       &                      \\
\hline
\end{tabular}
\end{center}
\end{table}

\begin{figure}[htp]
\centering
\subfigure[]{\includegraphics[width=.49\textwidth]{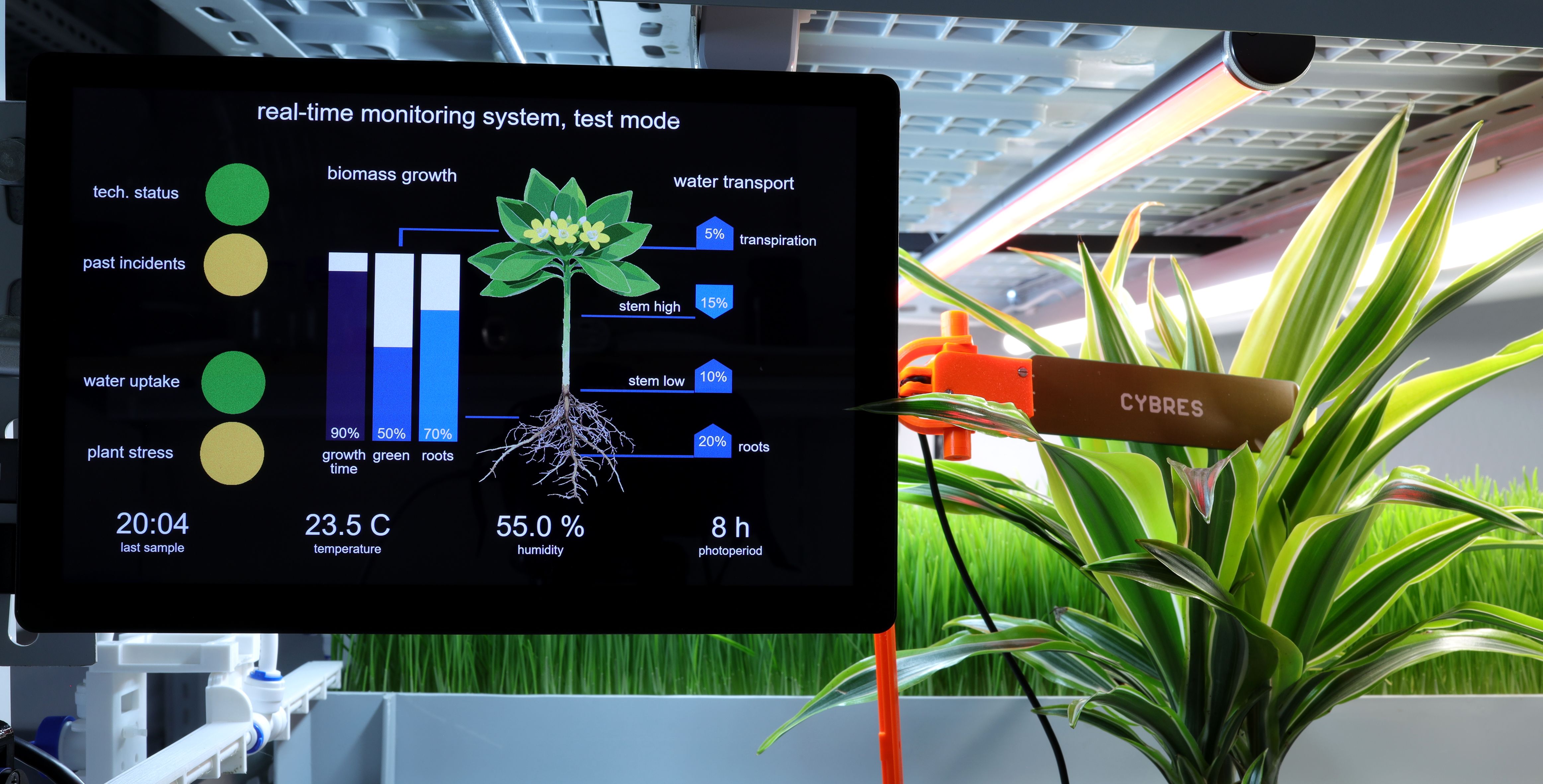}}
\subfigure[]{\includegraphics[width=.49\textwidth]{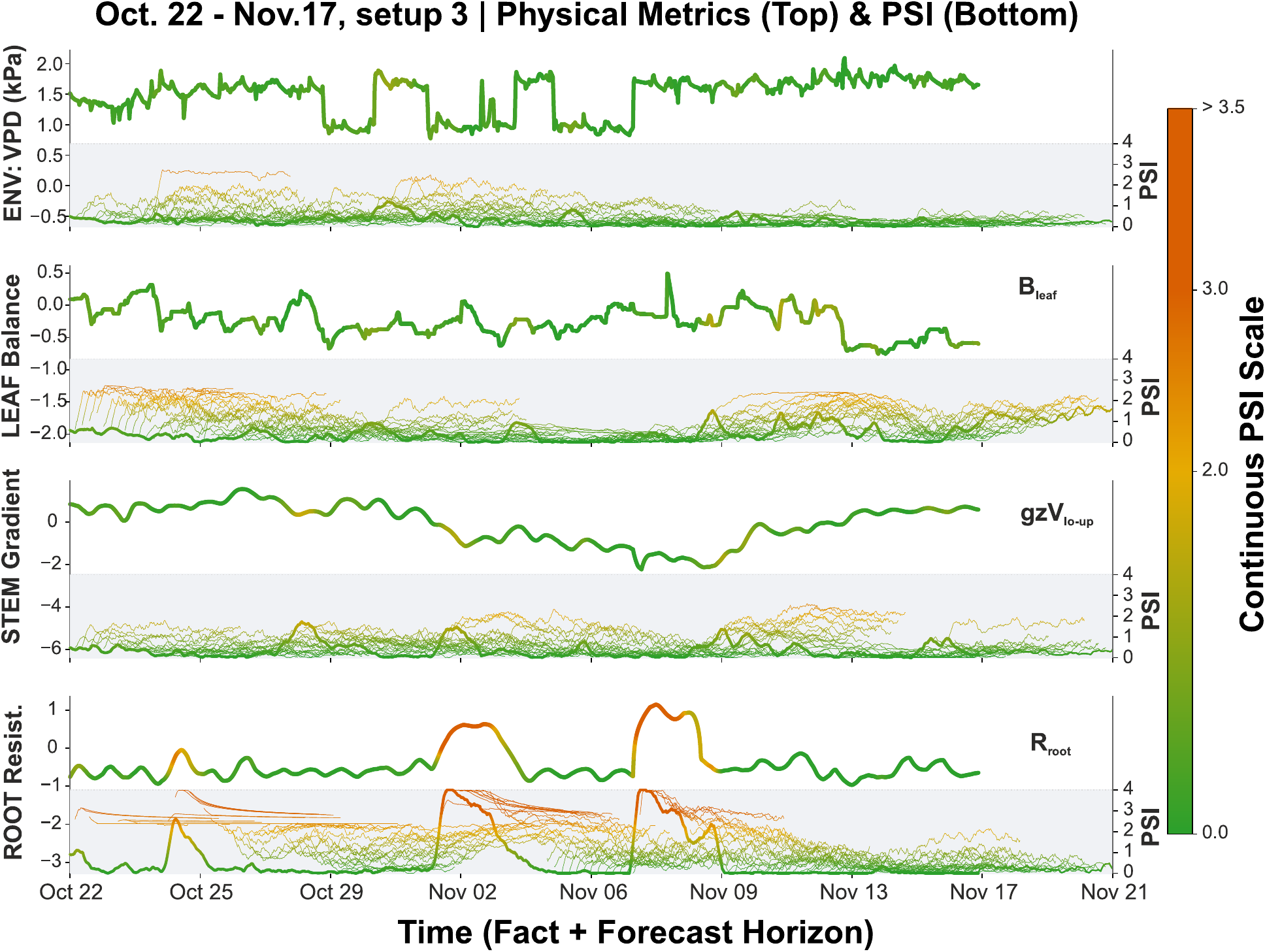}}
\caption{\small Experimental DT framework and diagnostic monitoring. \textbf{(a)} Physical setup showing the real-time monitoring system display alongside an instrumented plant platform with attached sensors. \textbf{(b)} Multi-compartment dynamic time-series evaluation (Oct. 22 – Nov. 17). Each subpanel displays the continuous physiological feature line (top, color-mapped by stress level) alongside corresponding 24-hour predictive PSI fans (bottom, highlighted within a grey background zone) across environmental (ENV), leaf (LEAF), stem (STEM), and root (ROOT) domains. \label{fig:realTimeSystem}}
\end{figure}

The framework was validated using two testing regimes: historical batch evaluation and real-time execution. In historical validation (144 days, October to March), plant stress states were known a priori. Raw sensor measurements were aggregated into dataframes and downsampled to 15-minute intervals. The AE processed 1- to 4-day input windows, while the dynamics predictor utilized 10 to 14 days of historical context to generate 5- to 7-day forecast fans at each sampling step. In real-time execution, the system operated continuously on an Edge PC for individual plants (Fig. \ref{fig:realTimeSystem}) and on a central server for plant clusters. Predictions evaluated dynamics up to 7 days ahead using 14 days of historical data. 

\textbf{I. Historical evaluation with multi-stress assessment.} Raw data and calculated biological parameters were normalized using global Z-scores to capture the long-term stress trends shown in Fig. \ref{fig:overviewHydrodynamics}. To assess dynamics capture under stress, latent state spaces ($Z_0, Z_1$) were mapped across four specialized sub-twins (ROOT, STEM, LEAF, ENV) using Transformer-AE, LSTM-AE, and MLP-VAE architectures (Fig. \ref{fig:ae_comparison}). Transformer-AE forms compact, separable attractors with minimal latent dispersion, clustering predicted states within active physiological regimes. LSTM-AE generates closed orbital trajectories characterized by a temporal phase lag. MLP-VAE constructs limit-cycle attractors, where stress transitions manifest as radial shifts from normal orbits.

To evaluate the latent space, we rely on the following observation: long-term physiological stress, such as low light and water deficit, suppresses metabolic activity, which in turn reduces phase velocity and compresses the trajectory into a localized cluster in the latent space $Z \in \mathbb{R}^N$. Consequently, the stronger the long-term stress, the more compact the behavioral cluster becomes. The cluster radius $r(t)$ quantifies spatial dispersion relative to a moving centroid over a window $W$:
\begin{equation}
\label{eq:stress_centroid1}
r(t) = \sqrt{\sum_{j=1}^{N} \left( z_{t, j} - \frac{1}{W} \sum_{k=t-W+1}^{t} z_{k, j} \right)^2}
\end{equation}
where $N$ is the number of latent dimensions, $z_{t, j}$ is the coordinate of dimension $j$ at time $t$, and $W$ is the window size. To calculate the stress index $PSI(t)$, an exponential decay function maps the unnormalized radius directly to a bounded stress metric:
\begin{equation}
\label{eq:stress_centroid2}
PSI(t) = S_{\max} \cdot \exp\left(-\lambda \cdot r(t)\right)
\end{equation}
where $S_{\max} = 4.0$ is the upper stress boundary and $\lambda$ is a fixed sensitivity decay coefficient. Physiological stasis ($r(t) \to 0$) yields maximum stress ($PSI(t) \to S_{\max}$), whereas active diurnal dynamics ($r(t) > 0$) reduce the index toward zero.

\begin{figure}[htp]
\centering
\subfigure{\includegraphics[width=.49\textwidth]{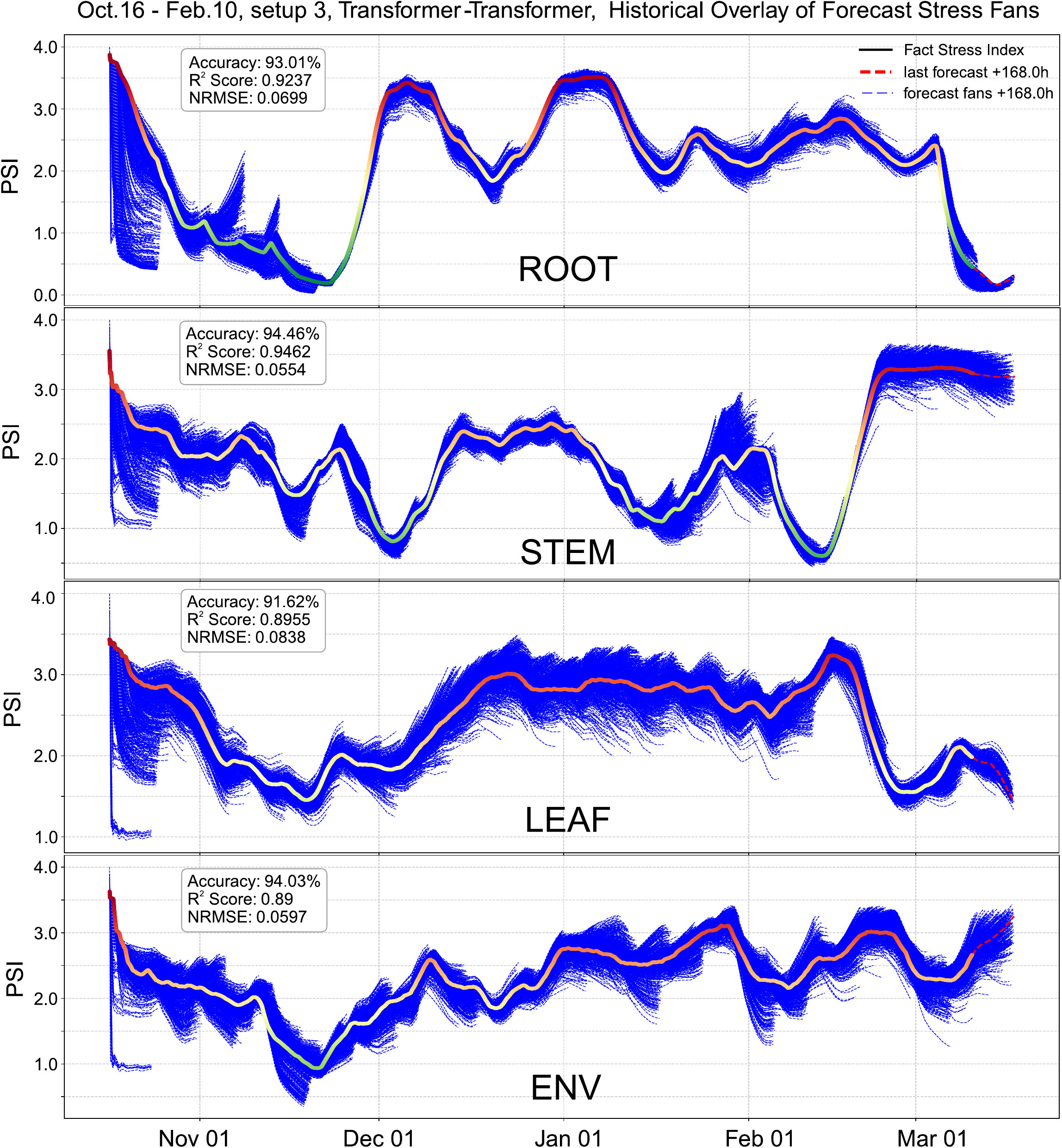}}
\caption{\small Detail view from the composite Fig. \ref{fig:ae_comparison} using the Transformer-Transformer architecture. The plots demonstrate 168-hour autoregressive forecast fans (blue dashed lines) overlaid against actual values (solid line) across a 144-day evaluation period. \label{fig:stress_fans}}
\end{figure}

Fig. \ref{fig:stress_fans} demonstrates the PSI dynamics across the 144-day monitoring period evaluated with the Transformer-Transformer model from Fig. \ref{fig:ae_comparison} using the stress function (\ref{eq:stress_centroid2}). Beginning in December, the declining daily photoperiod suppresses diurnal metabolic oscillations, driving a parallel increase in $PSI$ for the environment (ENV) and leaf (LEAF) subsystems. The cessation of irrigation in January initiates a prolonged drought response: stomatal closure maintains high LEAF stress ($PSI \approx 2.5\text{--}3.0$), while severe substrate depletion reduces root mobility to near-zero ($PSI \approx 3.5$ in ROOT). Re-watering on March 1 induces an immediate collapse of root stress ($PSI \to 0.1$) due to direct water uptake, whereas stem stress (STEM) exhibits a delayed recovery as xylem vessels refill and restore hydraulic capacitance. Notably, the optimal physiological period with all green $PSI$ status occurred between early November and the first week of December, whereas later low light primarily impacted the LEAF subsystem, and water deficit affected the STEM subsystem.

\begin{figure}[htp]
\centering
\subfigure{\includegraphics[width=.5\textwidth]{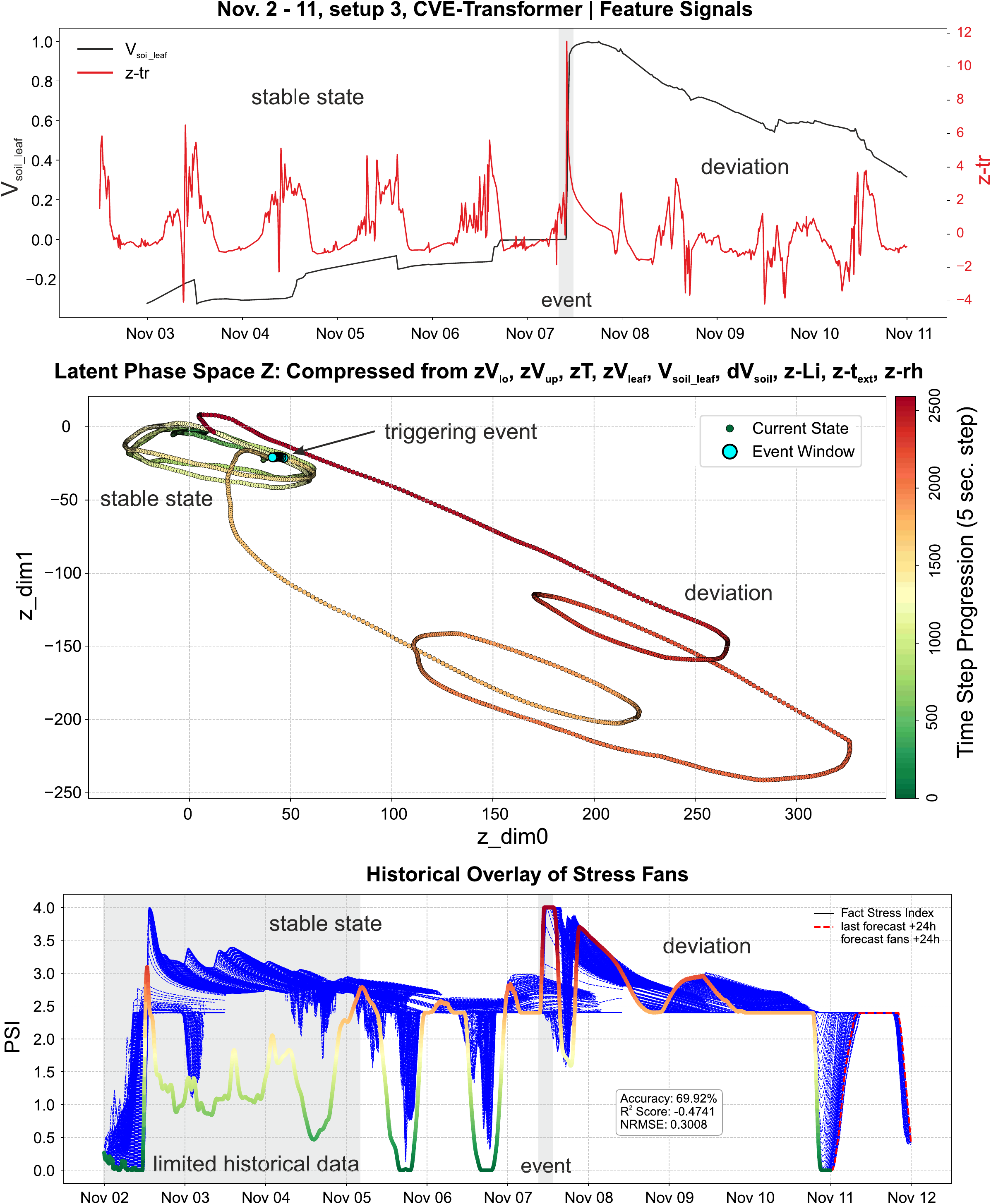}}
\caption{\small Dynamic stress tracking and latent trajectory breakdown during a triggered event (Nov. 2–11) with MLP-VAE. Top: Temporal profiles of physiological feature signals showing transitions from a stable state to deviation following an external event on Nov 7. Middle: Latent phase space representation ($Z_0, Z_1$) depicting the escape from the stable limit-cycle attractor and long-term orbital drift triggered during the event window. Bottom: Historical overlay of PSI forecast fans (+24h horizon) illustrating early stress detection and tracking accuracy across the experiment, highlighting the initial limited historical data period. \label{fig:ae_real_time} 
}
\end{figure}

\textbf{II. Real-time evaluation with inter-organ phase coherence.} Implementing real-time evaluation presents several challenges. First, the applied stressors are unknown a priori. The system cannot explicitly label healthy versus non-healthy states due to the absence of ground-truth annotations. Consequently, straightforward calibration and parameterization -- such as tuning the window $W$ in (\ref{eq:stress_centroid1}) or the coefficient $\lambda$ in (\ref{eq:stress_centroid2}) -- are not directly feasible. Second, long-term (multi-month) dynamics are not immediately observable in a real-time deployment; hence, the system must focus on daily intervals while incrementally accumulating historical data for long-term analysis. From this perspective, a real-time DT comprises distinct short- and long-term components and must initially learn baseline plant behavior.

To enable real-time execution, we leverage the following concept. A plant is a distributed dynamic system of interconnected organs, including roots, stems, and leaves. Under nominal conditions, these organs function as coupled oscillators, exhibiting spatiotemporal synchronization that manifests as close, concentric trajectories of multiple parameters within the latent space. To demonstrate this, we compress 9 z-scored variables across all compartments using an MLP-VAE, which preserves diurnal dynamics (see Fig. \ref{fig:ae_real_time}, 'stable region'). Stress events manifest as a breakdown in inter-organ phase coherence or a loss of latent space coupling (e.g., $Z_{\text{ROOT}} \leftrightarrow Z_{\text{STEM}} \leftrightarrow Z_{\text{LEAF}}$), which becomes observable prior to visible morphological changes. In Fig. \ref{fig:ae_real_time}, this appears as a deviation from 'stable states'. The digital twin monitors these shifts in latent phase locking and graph topology connectivity. Consequently, plant health can be formally defined as the maintenance of inter-organ dynamic coherence and the capacity to preserve physiological synchronization under external perturbations; for instance, post-perturbation dynamics in Fig. \ref{fig:ae_real_time} successfully return to the stable region.

To capture physiological degradation as a deviation from stable clusters, we introduce the Mahalanobis-based $PSI$. This index combines real-time autoencoder reconstruction errors with latent space dynamics, specifically integrating phase velocity and spatial displacement from a healthy attractor. The geometric deviation of the plant state is quantified using the Mahalanobis distance $D_M(t)$, which measures the distance between the current latent trajectory $z(t) \in \mathbb{R}^d$ and the unperturbed baseline centroid $\mu_0 \in \mathbb{R}^d$:
\begin{equation}
D_M(t) = \sqrt{\bigl(z(t) - \mu_0\bigr)^T \mathbf{\Sigma}_0^{-1} \bigl(z(t) - \mu_0\bigr)}
\end{equation}
where $\mathbf{\Sigma}_0 = \text{Cov}(Z_{\text{base}}) + \lambda \mathbf{I}$ represents the regularized covariance matrix computed over the initial baseline period, with $\lambda = 10^{-6}$ added for numerical stability. To map physical displacement onto a normalized scale, the raw distance is bounded into an adapted metric $S_{\text{dist}}(t) = \text{clip}\left(\frac{D_M(t) - 2.0}{1.0},\, 0,\, 4\right)$. The composite latent stress component $S_{\text{latent}}(t)$ integrates spatial displacement with phase velocity $S_{\text{vel}}(t) = \max(0, Z_{v})$, taking the form $0.3 S_{\text{vel}}(t) + 0.7 S_{\text{dist}}(t)$ under normal dynamics and transitioning entirely to $S_{\text{dist}}(t)$ when severe stress forces $D_M(t) > 3.5$. The overall index combines reconstruction error $S_{\text{MSE}}(t) = \max(0, Z_{\text{MSE}})$ with latent dynamics:
\begin{equation}
\label{eq:PSI_Mahalanobis}
\text{PSI}(t) = \text{clip}\left( w_{\text{mse}} S_{\text{MSE}}(t) + w_{\text{dz}} S_{\text{latent}}(t),\, 0,\, 4 \right),
\end{equation}
where the weighting coefficients are set to $w_{\text{mse}} = 0.3$ and $w_{\text{dz}} = 0.7$. This condition-dependent formulation overrides velocity dampening during prolonged drought, preventing detection blind spots. The consolidated output is strictly bounded within $[0, 4]$. This stress function is illustrated in Fig. \ref{fig:ae_real_time}, clearly demonstrating high stress values during perturbation events without requiring any a priori information.

\textbf{III. Final integration.} In the final deployment, we integrated the biological stress metrics from Sec. \ref{sec:stressDetection}, autoencoder feature extraction, and multi-step predictions from Sec. \ref{sec:re-evaluation} into a unified diagnostic visualization (Fig. \ref{fig:realTimeSystem}). This framework maps raw physiological measurements onto short- and long-term models within the digital twin, aligning data-driven stress evaluation with underlying biological mechanisms. The analysis is structured across plant compartments (ENV, LEAF, STEM, ROOT) to provide a spatially resolved characterization of multi-stress propagation and localized physiological impacts. Additionally, for rapid visual assessment, a simplified schematic isolates these functional compartments and represents their calibrated stress levels purely through traffic-light color coding (Fig. \ref{fig:realTimeSystem}(a)). This framework also integrates the LLM module from \cite{Kernbach_LLM26} for specific data aggregation and explanation tasks.

\section{Discussions}
\label{sec:Discussions}

\textbf{Plant Health and Stress.} Defining a framework for plant health remains a challenge in digital twin architectures. Existing literature evaluates plant status through isolated physiological metrics or molecular markers. However, non-molecular physiological indicators operate across distinct temporal regimes, diurnal fluctuations and cumulative degradation. A core insight from our evaluation is that plant health and stress cannot be modeled solely based on the signal reconstruction error ($e_{\text{rec}}$), see e.g., (\ref{eq:stress_definition}), as an indicator that the neural network has learned the plant dynamics and can forecast its physiological trajectories. Instead, a robust assessment requires a hybrid representation that combines data-driven features from the latent space with biological stress models.

Standard velocity-based estimators, such as phase velocity $\Vert dZ \Vert_2$ in PSI (\ref{eq:stress_centroid2}), respond to environmental fluctuations but fail during prolonged stress, where metabolic deceleration reduces phase movement to near zero. Distance-based metrics, such as Mahalanobis distance $D_M$ in PSI (\ref{eq:PSI_Mahalanobis}), quantify spatial displacement from the baseline state $\mu_0$ but omit short-term trajectory dynamics. Therefore, robust multi-stress evaluation requires integrating spatial displacement and phase velocity into a compartment-based metric. For single-stress evaluation, inter-organ phase coherence within the latent representation $Z(t)$ provides a robust indicator of global plant health, as detailed in Sec. \ref{sec:integrationBioAI}-II.

Furthermore, synthetic parameters evaluated in this study -- such as $V_{\text{soil\_leaf}}$, stem gradient $V_{\text{lo-up}}$, or root resistance $R_{\text{root}}$ -- provide  biological characterization of plant status within functional compartments. However, our experimental evaluations revealed that combining the complete set of 92 parameters  into a single feature space is inefficient, as these features capture distinct perspectives on plant physiology. Because different organs exhibit non-uniform responses to biotic and abiotic stressors, evaluating plant health is context-dependent and defined by the diagnostic objective. To resolve this, we leverage LLMs to dynamically construct data aggregations suited to specific analytical queries.

\textbf{Generative Architectures vs. Decoupled Encoder-Predictor Pipelines.} Current implementation relies on a decoupled pipeline: an autoencoder compresses metrics into a latent state, which a separate model uses for forecasting. This approach decouples state compression from dynamic evolution, simplifying health estimation. Transitioning to generative architectures (such as CVE-Transformers or TimeGAN) introduces a probabilistic representation $p(Z_{t} \mid X_t)$. This approach replaces point predictions with forecast distributions, where trajectory dispersion quantifies uncertainty. However, environmental noise artificially inflates variance, and iterative sampling increases computational latency on edge hardware. Evaluating these generative trade-offs forms future work.

\section{Conclusion}
\label{sec:Conclusion}

This paper demonstrates a hybrid framework integrating biological modeling with deep learning to characterize and predict plant physiological dynamics. By coupling AI-driven analytics with biological logic, the system enables interpretable and actionable agronomic insights, addressing key limitations of conventional black-box approaches. The sensor-rich architecture, comprising 12 electrochemical, multispectral, and dielectric sensors, captures 49 parameters of plant physiology in real time. In combination with 43 stress estimators encompassing morphological, endogenous/exogenous, and phenological traits, the framework characterizes complex responses to 3–4 concurrent stressors. With a prediction horizon of 4–7 days, the system is capable of anticipating the onset of physiological damage, offering a robust tool for proactive crop management.

Operating as a Digital Twin, the framework analyses short- and long-term temporal dynamics based on low-complexity 'traffic-light' indicators. The DT centers on a deep learning core that couples an autoencoder for latent dimensionality reduction with a forecasting module. Evaluation demonstrated that a Transformer-Transformer combination achieves the best predictive fidelity and latent representation topology. Three distinct stress evaluation metrics were formulated and evaluated: PSI based on latent phase shifts and signal prediction errors, phase velocity, and the Mahalanobis distance. For single-stress evaluation, inter-organ phase coherence represents a robust indicator of global plant health. The selection among these approaches depends directly on the target agronomic objectives. For practical deployment, we selected a set combining biological stress indicators with data-driven parameters. This hybrid biological-AI representation proved to be the most robust and reproducible across test scenarios.

The system is designed for in-situ deployment on low-power edge units and is adaptable to any species compatible with electrochemical, dielectric and multispectral sensing. Following an initial calibration period of 4–7 days, predictive performance improves with continued operation on the same plant. This technology demonstrates strong potential for precision, indoor, and controlled-environment agriculture by enabling proactive optimization of plant productivity.

\section{Acknowledgements}

The authors acknowledge the use of Gemini LLM (Google LLC, Mountain View, CA, USA) for time-series data alignment, closed-loop methodology synthesis, and text refinement. All conceptual conclusions and final manuscript reviews were performed exclusively by the human investigators, who remain fully accountable for the integrity of the published content.

\section{Author Contributions}

S.K.: Conceptualization, Methodology, Software, Writing - Original Draft; 
A.K.: Investigation, Data Curation, Formal Analysis, Validation, Writing - Review \& Editing; 
A.Y.: Investigation, Data Curation, Writing - Review \& Editing.

\section{Conflicts of Interest}

The intellectual property rights to the bio- and AI-related software and evolvable digital twin framework presented in this work belong to CYBRES GmbH. The authors declare no other competing financial interests.


\begin{thebibliography}{10}
\expandafter\ifx\csname url\endcsname\relax
  \def\url#1{\texttt{#1}}\fi
\expandafter\ifx\csname urlprefix\endcsname\relax\def\urlprefix{URL }\fi
\expandafter\ifx\csname href\endcsname\relax
  \def\href#1#2{#2} \def\path#1{#1}\fi

\bibitem{kernbach2026Ozone}
S.~Kernbach, In-situ biological ozone detection by measuring electrochemical
  impedances of plant tissues, Bioelectrochemistry 168 (2026) 109088.
\newblock \href {https://doi.org/10.1016/j.bioelechem.2025.109088}
  {\path{doi:10.1016/j.bioelechem.2025.109088}}.

\bibitem{Kernbach18Yeasten}
S.~Kernbach, O.~Kernbach, I.~Kuksin, A.~Kernbach, Y.~Nepomnyashchiy, T.~Dochow,
  A.~Bobrov, The biosensor based on electrochemical dynamics of fermentation in
  yeast \emph{Saccharomyces Cerevisiae}, Environmental Research 213 (2022)
  113535.
\newblock \href {https://doi.org/10.1016/j.envres.2022.113535}
  {\path{doi:10.1016/j.envres.2022.113535}}.

\bibitem{kernbach2024Biohybrid}
S.~Kernbach, Biofeedback-based closed-loop phytoactuation in vertical farming
  and controlled-environment agriculture, Biomimetics 9~(10) (2024).
\newblock \href {https://doi.org/10.3390/biomimetics9100640}
  {\path{doi:10.3390/biomimetics9100640}}.

\bibitem{Buss23}
E.~Buss, T.~Aust, M.~Wahby, T.-L. Rabbel, S.~Kernbach, H.~Hamann, Stimuli
  classification with electrical potential and impedance of living plants:
  Comparing discriminant analysis and deep learning methods, Bioinspiration \&
  biomimetics 18 (02 2023).
\newblock \href {https://doi.org/10.1088/1748-3190/acbad2}
  {\path{doi:10.1088/1748-3190/acbad2}}.

\bibitem{WEN2025696}
G.~Wen, B.-L. Ma, Decoding canola and oat crop health and productivity under
  drought and heat stress using bioelectrical signals and machine learning,
  Artificial Intelligence in Agriculture 15~(4) (2025) 696--706.
\newblock \href {https://doi.org/https://doi.org/10.1016/j.aiia.2025.04.006}
  {\path{doi:https://doi.org/10.1016/j.aiia.2025.04.006}}.

\bibitem{10.1038/s41598-025-26184-w}
T.~Alsanoosy, J.~Malik, Predicting plant stress using sam-l: novel
  self-adaptive-meta learner with xai based on soil moisture and chlorophyll
  analysis, Scientific Reports 15 (11 2025).
\newblock \href {https://doi.org/10.1038/s41598-025-26184-w}
  {\path{doi:10.1038/s41598-025-26184-w}}.

\bibitem{Morehead25}
A.~Morehead, L.~Atanackovic, A.~Hegde, Y.~Wang, F.~Boadu, J.~Selvaraj, A.~Tong,
  A.~Krishnapriyan, J.~Cheng, Flow matching for generative modeling in
  bioinformatics and computational biology (12 2025).
\newblock \href {https://doi.org/10.22541/au.175382408.89466370/v4}
  {\path{doi:10.22541/au.175382408.89466370/v4}}.

\bibitem{life12091430}
A.~Bhardwaj, S.~Kishore, D.~K. Pandey, Artificial intelligence in biological
  sciences, Life 12~(9) (2022).
\newblock \href {https://doi.org/10.3390/life12091430}
  {\path{doi:10.3390/life12091430}}.

\bibitem{dehghani2024}
N.~Dehghani, M.~Levin, \href{https://arxiv.org/abs/2411.15243}{Bio-inspired ai:
  Integrating biological complexity into artificial intelligence} (2024).
\newblock \href {http://arxiv.org/abs/2411.15243} {\path{arXiv:2411.15243}}.
\newline\urlprefix\url{https://arxiv.org/abs/2411.15243}

\bibitem{ZhouShen2024}
Y.~Zhou, X.~Shen, Z.~He, H.~Weng, W.~Chen, Utilizing ai-enhanced multi-omics
  integration for predictive modeling of disease susceptibility in functional
  phenotypes, Journal of Theory and Practice of Engineering Science 4~(02)
  (2024) 45--51.
\newblock \href {https://doi.org/10.53469/jtpes.2024.04(02).07}
  {\path{doi:10.53469/jtpes.2024.04(02).07}}.

\bibitem{Fages2020}
F.~Fages, Artificial Intelligence in Biological Modelling, Springer
  International Publishing, Cham, 2020, pp. 265--302.
\newblock \href {https://doi.org/10.1007/978-3-030-06170-8_8}
  {\path{doi:10.1007/978-3-030-06170-8_8}}.

\bibitem{pylianidis2021digital}
C.~Pylianidis, S.~Osinga, I.~N. Athanasiadis, Introducing digital twins to
  agriculture, Computers and Electronics in Agriculture 184 (2021) 105942.
\newblock \href {https://doi.org/10.1016/j.compag.2020.105942}
  {\path{doi:10.1016/j.compag.2020.105942}}.

\bibitem{verdouw2021digital}
C.~Verdouw, B.~Tekinerdogan, A.~Beulens, S.~Wolfert, Digital twins in smart
  farming: A review, Agricultural Systems 189 (2021) 103046.
\newblock \href {https://doi.org/10.1016/j.agsy.2020.103046}
  {\path{doi:10.1016/j.agsy.2020.103046}}.

\bibitem{OJO2026101935}
M.~Ojo, Y.~Wang, C.~Bua, M.~Sher, A.~Zahid, A crop digital twin system for
  predictive growth monitoring and adaptive light control in controlled
  environment agriculture, Internet of Things 37 (2026) 101935.
\newblock \href {https://doi.org/10.1016/j.iot.2026.101935}
  {\path{doi:10.1016/j.iot.2026.101935}}.

\bibitem{11569199}
A.~D. Lo, E.~N. Furqon, J.~Islam, I.~Farady, R.~Concepcion, C.-Y. Lin, Dynamic
  two-stage autoencoder selection for robust anomaly detection in plant
  electrophysiological signal, in: 2025 IEEE 17th International Conference on
  Humanoid, Nanotechnology, Information Technology, Communication and Control,
  Environment, and Management (HNICEM), 2025, pp. 1--6.
\newblock \href {https://doi.org/10.1109/HNICEM69498.2025.11569199}
  {\path{doi:10.1109/HNICEM69498.2025.11569199}}.

\bibitem{sharma2025variationalautoencoders}
B.~Sharma, J.~Kumar, \href{https://arxiv.org/abs/2510.03266}{Variational
  autoencoders-based detection of extremes in plant productivity in an earth
  system model} (2025).
\newblock \href {http://arxiv.org/abs/2510.03266} {\path{arXiv:2510.03266}}.
\newline\urlprefix\url{https://arxiv.org/abs/2510.03266}

\bibitem{Cum25}
F.~Cum, L.~Alfarano, M.~Pugliese, D.~Demarchi, U.~Garlando, Lstm neural
  networks anomaly detection for biotic and abiotic early stress detection on
  tomato plants, IEEE Transactions on AgriFood Electronics 3 (2025) 348--356.
\newblock \href {https://doi.org/10.1109/TAFE.2025.3605825}
  {\path{doi:10.1109/TAFE.2025.3605825}}.

\bibitem{kingma2019introduction}
D.~P. Kingma, M.~Welling, \href{https://doi.org/10.1561/2200000056}{An
  introduction to variational autoencoders}, Foundations and
  Trends{\textregistered} in Machine Learning 12~(4) (2019) 307--392.
\newblock \href {https://doi.org/10.1561/2200000056}
  {\path{doi:10.1561/2200000056}}.
\newline\urlprefix\url{https://doi.org/10.1561/2200000056}

\bibitem{hochreiter1997long}
S.~Hochreiter, J.~Schmidhuber, Long short-term memory, Neural Computation 9~(8)
  (1997) 1735--1780.
\newblock \href {https://doi.org/10.1162/neco.1997.9.8.1735}
  {\path{doi:10.1162/neco.1997.9.8.1735}}.

\bibitem{vaswani2017attention}
A.~Vaswani, N.~Shazeer, N.~Parmar, J.~Uszkoreit, L.~Jones, A.~N. Gomez,
  {\L}.~Kaiser, I.~Polosukhin, Attention is all you need, in: Advances in
  Neural Information Processing Systems, Vol.~30, 2017, pp. 5998--6008.
\newblock \href {https://doi.org/10.5555/3295222.3295349}
  {\path{doi:10.5555/3295222.3295349}}.

\bibitem{CYBAPP29}
S.~Kernbach,
  \href{https://cybres.eu/download/CYBRES_Application_Note_29_outdoor_system.pdf}{Application
  Note 29. Application Note 29. Outdoor Multi-Channel Phytosensor System},
  CYBRES GmbH, 2025.
\newblock \href {https://doi.org/10.13140/RG.2.2.24735.32163}
  {\path{doi:10.13140/RG.2.2.24735.32163}}.
\newline\urlprefix\url{https://cybres.eu/download/CYBRES_Application_Note_29_outdoor_system.pdf}

\bibitem{10.1093/jxb/erq018}
V.~De~Schepper, K.~Steppe, Development and verification of a water and sugar
  transport model using measured stem diameter variations, Journal of
  Experimental Botany 61~(8) (2010) 2083--2099.
\newblock \href {https://doi.org/10.1093/jxb/erq018}
  {\path{doi:10.1093/jxb/erq018}}.

\bibitem{STEUDLE1997259}
E.~Steudle, Water transport across plant tissue: Role of water channels,
  Biology of the Cell 89~(5) (1997) 259--273.
\newblock \href {https://doi.org/10.1016/S0248-4900(97)83378-3}
  {\path{doi:10.1016/S0248-4900(97)83378-3}}.

\bibitem{quiroz:hal-02512338}
R.~Quiroz, I.~Moya, H.~Loayza, A.~Ounis, Y.~Goulas, M.~Llanos~Lopez, {Canopy
  chlorophyll fluorescence applied to stress detection using an easy-to-build
  micro-lidar}, {Photosynthesis Research} 142~(1) (2019) 1--15.
\newblock \href {https://doi.org/10.1007/s11120-019-00642-9}
  {\path{doi:10.1007/s11120-019-00642-9}}.

\bibitem{agronomy12051174}
T.~N. Tran, R.~Keller, V.~Q. Trinh, K.~Q. Tran, R.~Kaldenhoff, Multi-channel
  spectral sensors as plant reflectance measuring devices--toward the usability
  of spectral sensors for phenotyping of sweet basil (ocimum basilicum),
  Agronomy 12~(5) (2022).
\newblock \href {https://doi.org/10.3390/agronomy12051174}
  {\path{doi:10.3390/agronomy12051174}}.

\bibitem{rouse1974monitoring}
J.~W. Rouse, R.~H. Haas, J.~A. Schell, D.~W. Deering, Monitoring the vernal
  advancement and retrogradation (green wave effect) of natural vegetation,
  NASA/GSFC Type III Third ERTS-1 Symposium 1 (1974) 309--317.

\bibitem{tucker1979red}
C.~J. Tucker, Red and photographic infrared linear combinations for monitoring
  vegetation, Remote Sensing of Environment 8~(2) (1979) 127--150.
\newblock \href {https://doi.org/10.1016/0034-4257(79)90013-0}
  {\path{doi:10.1016/0034-4257(79)90013-0}}.

\bibitem{gitelson1996use}
A.~A. Gitelson, Y.~J. Kaufman, M.~N. Merzlyak, Use of a green channel in remote
  sensing of global vegetation from eos-modis, Remote Sensing of Environment
  58~(3) (1996) 289--298.
\newblock \href {https://doi.org/10.1016/S0034-4257(96)00072-7}
  {\path{doi:10.1016/S0034-4257(96)00072-7}}.

\bibitem{CYBAPP28}
S.~Kernbach,
  \href{https://cybres.eu/download/CYBRES_Application_Note_28.pdf}{Application
  Note 28. Using phytosensor in precision agriculture, vertical farms,
  hydroponics and agricultural AI applications}, CYBRES GmbH, 2025.
\newblock \href {https://doi.org/10.13140/RG.2.2.31541.13288}
  {\path{doi:10.13140/RG.2.2.31541.13288}}.
\newline\urlprefix\url{https://cybres.eu/download/CYBRES_Application_Note_28.pdf}

\bibitem{Ghoneim22}
M.~Ghoneim, S.~Gadallah, L.~Said, A.~Eltawil, A.~Radwan, A.~Madian, Plant stem
  tissue modeling and parameter identification using metaheuristic optimization
  algorithms, Scientific Reports 12 (03 2022).
\newblock \href {https://doi.org/10.1038/s41598-022-06737-z}
  {\path{doi:10.1038/s41598-022-06737-z}}.

\bibitem{10.1002/vzj2.20082}
S.~Ehosioke, F.~Nguyen, S.~Rao, T.~Kremer, E.~Placencia-Gomez, J.~A. Huisman,
  A.~Kemna, M.~Javaux, S.~Garre, Sensing the electrical properties of roots: A
  review, Vadose Zone Journal 19~(1) (2020) e20082.
\newblock \href {https://doi.org/10.1002/vzj2.20082}
  {\path{doi:10.1002/vzj2.20082}}.

\bibitem{10.3389/fphys.2023.1132911}
B.~K. Choi, N.~Katoch, J.~A. Park, J.~W. Kim, T.~I. Oh, H.~J. Kim, E.~J. Woo,
  Measurement of extracellular volume fraction using magnetic resonance-based
  conductivity tensor imaging, Frontiers in Physiology Volume 14 - 2023 (2023).
\newblock \href {https://doi.org/10.3389/fphys.2023.1132911}
  {\path{doi:10.3389/fphys.2023.1132911}}.

\bibitem{KASKONIENE2010801}
V.~Kaskoniene, P.~Venskutonis, V.~Ceksteryte, Carbohydrate composition and
  electrical conductivity of different origin honeys from lithuania, LWT - Food
  Science and Technology 43~(5) (2010) 801--807.
\newblock \href {https://doi.org/10.1016/j.lwt.2010.01.007}
  {\path{doi:10.1016/j.lwt.2010.01.007}}.

\bibitem{Khateeb21}
N.~El-Khateeb, M.~Salem, The pivotal role of arbuscular mycorrhizal fungi and
  bradirhzobium japonicum in improvement growth of soybean plants grown under
  drought stress, Current Science International (05 2021).

\bibitem{Liu21}
Y.~Liu, D.~Li, J.~Qian, B.~Di, G.~Zhang, Z.~Ren, Electrical impedance
  spectroscopy (eis) in plant roots research: a review, Plant Methods 17 (11
  2021).
\newblock \href {https://doi.org/10.1186/s13007-021-00817-3}
  {\path{doi:10.1186/s13007-021-00817-3}}.

\bibitem{10.1093/jxb/erp352}
A.~D. Peuke, Correlations in concentrations, xylem and phloem flows, and
  partitioning of elements and ions in intact plants. a summary and statistical
  re-evaluation of modelling experiments in ricinus communis, Journal of
  Experimental Botany 61~(3) (2009) 635--655.
\newblock \href {https://doi.org/10.1093/jxb/erp352}
  {\path{doi:10.1093/jxb/erp352}}.

\bibitem{paulus2019microscopic}
S.~Paulus, Measuring crops in 3d: Using geometry for plant phenotyping, Plant
  Methods 15~(1) (2019) 103.
\newblock \href {https://doi.org/10.1186/s13007-019-0490-0}
  {\path{doi:10.1186/s13007-019-0490-0}}.

\bibitem{ZHANG2026}
R.~Zhang, W.~Jing, Z.~Zhang, H.~Yan, H.~Zhang, J.~Gao, X.~Zhou, N.~Ma, An
  overview: Functional-structural plant model in simulating the growth and
  development of greenhouse horticultural crops, Horticultural Plant Journal
  (2026).
\newblock \href {https://doi.org/10.1016/j.hpj.2026.01.005}
  {\path{doi:10.1016/j.hpj.2026.01.005}}.

\bibitem{ranjan2026generative}
P.~Ranjan, A.~Nandal, S.~Agarwal, R.~Kumar, A dive into generative adversarial
  networks in the world of hyperspectral imaging: A survey of the state of the
  art, Remote Sensing 18~(2) (2026) 196.
\newblock \href {https://doi.org/10.3390/rs18020196}
  {\path{doi:10.3390/rs18020196}}.

\bibitem{karniadakis2021physics}
G.~E. Karniadakis, I.~G. Kevrekidis, L.~Lu, P.~Perdikaris, S.~Wang, L.~Yang,
  Physics-informed machine learning, Nature Reviews Physics 3~(6) (2021)
  422--440.
\newblock \href {https://doi.org/10.1038/s42254-021-00314-5}
  {\path{doi:10.1038/s42254-021-00314-5}}.

\bibitem{s26041122}
A.~Matabber, L.~L.-N. Rhuhanga, S.~Agehara, M.~Mozafarian,
  \href{https://www.mdpi.com/1424-8220/26/4/1122}{Artificial intelligence (ai)
  in detection of abiotic stress in plants: A review}, Sensors 26~(4) (2026).
\newblock \href {https://doi.org/10.3390/s26041122}
  {\path{doi:10.3390/s26041122}}.
\newline\urlprefix\url{https://www.mdpi.com/1424-8220/26/4/1122}

\bibitem{10.3389/fpls.2023.1003150}
S.~Das~Choudhury, S.~Saha, A.~Samal, A.~Mazis, T.~Awada, Drought stress
  prediction and propagation using time series modeling on multimodal plant
  image sequences, Frontiers in Plant Science Volume 14 - 2023 (2023).
\newblock \href {https://doi.org/10.3389/fpls.2023.1003150}
  {\path{doi:10.3389/fpls.2023.1003150}}.

\bibitem{Kernbach_LLM26}
S.~Kernbach, Closed-loop llm co-pilots for digital agriculture (07 2026).
\newblock \href {https://doi.org/10.13140/RG.2.2.22313.97126}
  {\path{doi:10.13140/RG.2.2.22313.97126}}.

\bibitem{zhang2023plants}
Y.~Zhang, J.~Xu, R.~Li, Y.~Ge, Y.~Li, R.~Li, Plants' response to abiotic
  stress: Mechanisms and strategies, International journal of molecular
  sciences 24~(13) (2023) 10915.
\newblock \href {https://doi.org/10.3390/ijms241310915}
  {\path{doi:10.3390/ijms241310915}}.

\bibitem{ghatak2018metabolomics}
A.~Ghatak, P.~Chaturvedi, W.~Weckwerth, Metabolomics in plant stress
  physiology, Plant genetics and molecular biology (2018) 187--236\href
  {https://doi.org/10.1007/10_2017_55} {\path{doi:10.1007/10_2017_55}}.

\bibitem{xu2022circadian}
X.~Xu, L.~Yuan, Q.~Xie, The circadian clock ticks in plant stress responses,
  Stress biology 2~(1) (2022) 15.
\newblock \href {https://doi.org/10.1007/s44154-022-00040-7}
  {\path{doi:10.1007/s44154-022-00040-7}}.

\bibitem{roitberg2024compensatory}
B.~Roitberg, E.~T. Krause, C.~Li, Compensatory growth: an adaptation to
  environmental stress in plants and animals (2024).
\newblock \href {https://doi.org/10.3389/fpls.2024.1395038}
  {\path{doi:10.3389/fpls.2024.1395038}}.

\bibitem{10.3389/fpls.2013.00496}
T.~Holtta, M.~Kurppa, E.~Nikinmaa, Scaling of xylem and phloem transport
  capacity and resource usage with tree size, Frontiers in Plant Science Volume
  4 - 2013 (2013).
\newblock \href {https://doi.org/10.3389/fpls.2013.00496}
  {\path{doi:10.3389/fpls.2013.00496}}.

\bibitem{Lambers19}
H.~Lambers, R.~Oliveira, Plant water relations, in: Plant Physiological
  Ecology, Springer, Cham., 2019, pp. 187--263.
\newblock \href {https://doi.org/10.1007/978-3-030-29639-1_5}
  {\path{doi:10.1007/978-3-030-29639-1_5}}.

\bibitem{10.3389/fpls.2021.615457}
G.~Sakurai, S.~J. Miklavcic, On the efficacy of water transport in leaves. a
  coupled xylem-phloem model of water and solute transport, Frontiers in Plant
  Science 12 (2021).
\newblock \href {https://doi.org/10.3389/fpls.2021.615457}
  {\path{doi:10.3389/fpls.2021.615457}}.

\bibitem{f13040583}
H.~Lu, H.~Sun, J.~Long, Analysis of plant water transport mechanism and water
  requirement for growth based on the effect of thermal environment, Forests
  13~(4) (2022).
\newblock \href {https://doi.org/10.3390/f13040583}
  {\path{doi:10.3390/f13040583}}.

\bibitem{cells13020154}
M.~Suslov, A.~Daminova, J.~Egorov, Real-time dynamics of water transport in the
  roots of intact maize plants in response to water stress: The role of
  aquaporins and the contribution of different water transport pathways, Cells
  13~(2) (2024).
\newblock \href {https://doi.org/10.3390/cells13020154}
  {\path{doi:10.3390/cells13020154}}.

\bibitem{Costa_2021}
L.~S. Costa, C.~O. De~Moura, S.~J. Bucci, J.~Sonsin-Oliveira, S.~M. Gomes,
  M.~M. D.~C. Bustamante, Nutrient enrichment changes water transport
  structures of savanna woody plants, Environmental Research Letters 16~(5)
  (2021) 055021.
\newblock \href {https://doi.org/10.1088/1748-9326/abe6c5}
  {\path{doi:10.1088/1748-9326/abe6c5}}.

\bibitem{GAMON199235}
J.~Gamon, J.~Pe?uelas, C.~Field, A narrow-waveband spectral index that tracks
  diurnal changes in photosynthetic efficiency, Remote Sensing of Environment
  41~(1) (1992) 35--44.
\newblock \href {https://doi.org/10.1016/0034-4257(92)90059-S}
  {\path{doi:10.1016/0034-4257(92)90059-S}}.

\bibitem{GITELSON1994286}
A.~Gitelson, M.~N. Merzlyak, Spectral reflectance changes associated with
  autumn senescence of aesculus hippocastanum l. and acer platanoides l.
  leaves. spectral features and relation to chlorophyll estimation, Journal of
  Plant Physiology 143~(3) (1994) 286--292.
\newblock \href {https://doi.org/10.1016/S0176-1617(11)81633-0}
  {\path{doi:10.1016/S0176-1617(11)81633-0}}.

\bibitem{10.1016/S0176-1617(96)80284-7}
A.~Gitelson, M.~Merzlyak, Signature analysis of leaf reflectance spectra:
  Algorithm development for remote sensing of chlorophyll, Journal of Plant
  Physiology 148 (1996) 494--500.
\newblock \href {https://doi.org/10.1016/S0176-1617(96)80284-7}
  {\path{doi:10.1016/S0176-1617(96)80284-7}}.

\bibitem{DATT199930}
B.~Datt, A new reflectance index for remote sensing of chlorophyll content in
  higher plants: Tests using eucalyptus leaves, Journal of Plant Physiology
  154~(1) (1999) 30--36.
\newblock \href {https://doi.org/10.1016/S0176-1617(99)80314-9}
  {\path{doi:10.1016/S0176-1617(99)80314-9}}.

\bibitem{AVELINO2025110733}
A.~P. Avelino, F.~M. Almeida-Jesus, C.~T. Hotta, No time to die: plant rhythms
  under environmental stresses, Plant Physiology and Biochemistry (2025)
  110733\href {https://doi.org/10.1016/j.plaphy.2025.110733}
  {\path{doi:10.1016/j.plaphy.2025.110733}}.

\bibitem{10.1007/s44154-022-00040-7}
X.~Xu, L.~Yuan, Q.~Xie, The circadian clock ticks in plant stress responses,
  Stress Biology 2 (03 2022).
\newblock \href {https://doi.org/10.1007/s44154-022-00040-7}
  {\path{doi:10.1007/s44154-022-00040-7}}.

\bibitem{j.1469-8137.2011.04039.x}
I.~Prieto, C.~Armas, F.~I. Pugnaire, Water release through plant roots: new
  insights into its consequences at the plant and ecosystem level, New
  Phytologist 193~(4) (2012) 830--841.
\newblock \href {https://doi.org/10.1111/j.1469-8137.2011.04039.x}
  {\path{doi:10.1111/j.1469-8137.2011.04039.x}}.

\bibitem{10.1029/2024WR037719}
N.~Romano, C.~Mazzitelli, P.~Nasta, Root-zone water-storage capacity and
  uncertainty: An intrinsic factor affecting agroecosystem resilience to
  drought, Water Resources Research 61~(1) (2025) e2024WR037719.
\newblock \href {https://doi.org/10.1029/2024WR037719}
  {\path{doi:10.1029/2024WR037719}}.

\bibitem{10.1186/s13007-022-00927-6}
H.~Villesseche, M.~Ecarnot, E.~Ballini, R.~Bendoula, N.~Gorretta, P.~Roumet,
  Unsupervised analysis of nirs spectra to assess complex plant traits: leaf
  senescence as a use case, Plant Methods 18 (08 2022).
\newblock \href {https://doi.org/10.1186/s13007-022-00927-6}
  {\path{doi:10.1186/s13007-022-00927-6}}.

\bibitem{10.1093/jxb/erv270}
S.~lu, X.~Lu, W.~Zhao, Y.~Liu, Z.~Wang, K.~Omasa, Comparing vegetation indices
  for remote chlorophyll measurement of white poplar and chinese elm leaves
  with different adaxial and abaxial surfaces, Journal of experimental botany
  66 (06 2015).
\newblock \href {https://doi.org/10.1093/jxb/erv270}
  {\path{doi:10.1093/jxb/erv270}}.

\bibitem{s25072198}
P.~Lopin, P.~Nawsang, S.~Laywisadkul, K.~V. Lopin, Evaluation of low-cost
  multi-spectral sensors for measuring chlorophyll levels across diverse leaf
  types, Sensors 25~(7) (2025).
\newblock \href {https://doi.org/10.3390/s25072198}
  {\path{doi:10.3390/s25072198}}.

\bibitem{10.3390/agronomy12051174}
T.~Nam~Trung, R.~Keller, V.~Trinh, T.~Khanh, R.~Kaldenhoff, Multi-channel
  spectral sensors as plant reflectance measuring devices-toward the usability
  of spectral sensors for phenotyping of sweet basil (ocimum basilicum),
  Agronomy 12 (05 2022).
\newblock \href {https://doi.org/10.3390/agronomy12051174}
  {\path{doi:10.3390/agronomy12051174}}.

\bibitem{10.3389/fpls.2025.1546373}
L.~Li, J.~Guo, S.~Wang, W.~Zhou, Y.~Huo, G.~Wei, Y.~Shi, L.~Li, In situ
  flexible wearable tomato growth sensor: monitoring of leaf physiological
  characteristics, Frontiers in Plant Science Volume 16 - 2025 (2025).
\newblock \href {https://doi.org/10.3389/fpls.2025.1546373}
  {\path{doi:10.3389/fpls.2025.1546373}}.

\bibitem{kramer1991nonlinear}
M.~A. Kramer, Nonlinear principal component analysis using autoassociative
  neural networks, AIChE Journal 37~(2) (1991) 233--243.
\newblock \href {https://doi.org/10.1002/aic.690370209}
  {\path{doi:10.1002/aic.690370209}}.

\end{thebibliography}

\end{document}